\documentclass[]{fairmeta}

\usepackage{amsmath,amssymb}
\usepackage{tabularx,makecell,longtable,array}
\usepackage{enumitem,placeins}
\usepackage{pifont}
\usepackage{newtxtext,newtxmath}
\usepackage[scaled=0.86]{beramono}
\usepackage{tgheros}

\setlist{itemsep=2pt,topsep=3pt}
\definecolor{accent}{HTML}{1B4B8F}
\definecolor{muted}{HTML}{5B6470}
\newcommand{\bench}{OpenPhysics-Bench}
\newcommand{\ms}[1]{\textsf{L#1}}

\newenvironment{paperfigure}[1][!tbp]{\begin{figure}[#1]}{\end{figure}}


\input{data/numbers.tex}

\newcommand{\paperDisplayTitle}{OpenPhysics-Bench:\\[2pt]Measuring Autonomous AI Research\\at the Frontier of Physics}

\title{\paperDisplayTitle}

\author[1]{Yixiong Chen}
\author[2]{Yue Ma}
\author[3]{Shujia Liang}
\author[3]{Bo Liu}
\author[4]{Yichen Feng}
\author[5]{Xinyi Bai}
\author[6]{Yitong Li}
\author[7]{Xinyang Han}
\author[4]{Yuetai Li}
\author[8]{Cara Li}
\author[7]{Yiyou Sun}
\author[9]{Sunan Xiang}
\author[2]{Weichen Zhang}
\author[10]{Zhuofeng Li}
\author[11,\ast]{Bartłomiej Czech}
\author[12,\ast,\dagger]{Xiaoyan Fan}
\author[12,\ast,\dagger]{Huanhai Zhou}
\author[13,\dagger]{Uday Singh}
\author[11,\dagger]{Huta Banjade}
\author[14,\dagger]{Somnath Das}
\author[15,\dagger]{Kenneth Shum}
\author[15,\dagger]{Yunlin Peng}
\author[2,\dagger]{Kangkai Liang}
\author[16,\dagger]{Jionghao Wang}
\author[17,\dagger]{Kaouther Tlili}
\author[11,\dagger]{Liangchen Yan}
\author[18,\dagger]{Chenzhuo Xue}
\author[19,20,\dagger]{Yixian Chen}
\author[11,\dagger]{Hodjat Mariji}
\author[21,\dagger]{Yufeng Wang}
\author[11,\dagger]{Yuan He}
\author[22,\dagger]{Xiao Huang}
\author[7,\dagger]{Ke Lin}
\author[23,\dagger]{Ru Wang}
\author[11,\dagger]{Jinduo Zhang}
\author[24,\dagger]{Morteza Ahmadi}
\author[11,\dagger]{Lakhan Bainsla}
\author[25,\dagger]{Shizai Chu}
\author[26,\dagger]{Sergei Dyda}
\author[27,\dagger]{Paul Escapil-Inchauspé}
\author[28,\dagger]{Chao Han}
\author[11,\dagger]{Kangqiao Liu}
\author[29,\dagger]{Nisha Sheoran}
\author[11,\dagger]{Khuram Walayat}
\author[11,\dagger]{Chongyuan Xu}
\author[25,\dagger]{Saiyang Zhang}
\author[11,\dagger]{Chengqi Zhang}
\author[2,\dagger]{Zehong Zhao}
\author[30,\dagger]{Min Chen}
\author[11,\dagger]{Xiao Cui}
\author[2,\dagger]{Chan Li}
\author[31,\dagger]{Xinge Liu}
\author[32,\dagger]{Zheng Miao}
\author[33,\dagger,\S]{Shang Wang}
\author[2,\dagger]{Fu Xu}
\author[34,\dagger]{Lida Xu}
\author[11,\dagger]{Zhongyi Yang}
\author[35,\dagger]{Allen Zang}
\author[11,\dagger]{Minhan Gao}
\author[15,\dagger]{Fubin Yan}
\author[15,\dagger]{Ruxuan Dong}
\author[7,\dagger]{Jingxu Xie}
\author[36,\ddagger]{Liheng Lai}
\author[36,\ddagger]{Anthony Qin}
\author[36,\ddagger]{Yifan Wang}
\author[36,\ddagger]{Ted Rothschild}
\author[36,\ddagger]{Anwesha Mishra}
\author[36,\ddagger]{Rudra Bharat}
\author[36,\ddagger]{Muktahal Birring}
\author[37,\S]{Robert S. MacKay}
\author[4,\S]{Radha Poovendran}
\author[38,\S]{Péter Kránitz}
\author[1,\S]{Alan Yuille}
\affiliation[1]{Johns Hopkins University}
\affiliation[2]{University of California San Diego}
\affiliation[3]{Stanford University}
\affiliation[4]{University of Washington}
\affiliation[5]{Cornell University}
\affiliation[6]{The University of Hong Kong}
\affiliation[7]{University of California, Berkeley}
\affiliation[8]{Harvard University}
\affiliation[9]{Google}
\affiliation[10]{Texas A\&M University}
\affiliation[11]{Independent researcher}
\affiliation[12]{The Hong Kong University of Science and Technology}
\affiliation[13]{IISER Thiruvananthapuram}
\affiliation[14]{University of Hyderabad}
\affiliation[15]{The Chinese University of Hong Kong}
\affiliation[16]{Stockholm University}
\affiliation[17]{INSP Paris}
\affiliation[18]{University of Virginia}
\affiliation[19]{Princeton University}
\affiliation[20]{Flatiron Institute}
\affiliation[21]{Stony Brook University}
\affiliation[22]{Duke University}
\affiliation[23]{The University of Tokyo}
\affiliation[24]{Tampere University}
\affiliation[25]{University of Texas at Austin}
\affiliation[26]{University of Alabama}
\affiliation[27]{Universidad Adolfo Ibáñez}
\affiliation[28]{Ansys (Synopsys)}
\affiliation[29]{ICTP-SISSA Trieste}
\affiliation[30]{University of Pittsburgh}
\affiliation[31]{University of Toronto}
\affiliation[32]{Lehigh University}
\affiliation[33]{Technion – Israel Institute of Technology}
\affiliation[34]{University of Maryland}
\affiliation[35]{University of Chicago}
\affiliation[36]{AfterQuery}
\affiliation[37]{University of Warwick}
\affiliation[38]{HUN-REN Wigner Research Centre for Physics}
\contribution[\ast]{Problem authors}
\contribution[\dagger]{Expert reviewers}
\contribution[\ddagger]{Review sponsor (AfterQuery)}
\contribution[\S]{Advisory committee}

\abstract{Can autonomous AI agents make verifiable advances on open problems in physics? Answering this question requires measuring scientific progress when the optimal solution is unknown. We introduce \bench{}, a benchmark of \val{nFull} research tasks across seven subdomains of physics, including \val{nOpenTasks} open research problems. Each task establishes a research reference from the literature or verified results and uses a programmatic verifier to measure further progress. The benchmark is validated through domain-expert review, adversarial verifier testing, and trajectory audits. Using \bench{}, we evaluate \val{nModels} model--harness configurations across \val{nRunsFmt} autonomous research runs, with a six-hour budget per task. AI agents advance beyond established research references on \val{nTasksAnyL3} of the \val{nOpenTasks} open problems. Agents are more successful at advancing existing results through rigorous proofs and certified computations than through new constructions or optimization. Beyond benchmark performance, these experiments yield \val{funnel.novel} new scientific results identified through independent verification and literature comparison. Among them, agents establish optimal distances for seven quantum error-correcting code-table entries, rigorously prove the existence of periodic three-body orbits, and construct a configuration of five equal positive charges with more equilibrium points than conjectured by Maxwell.
}

\date{December 12, 2026}
\correspondence{Yixiong Chen (\href{mailto:ychen646@jh.edu}{ychen646@jh.edu})}
\metadata[Leaderboard and trajectories]{\url{https://openrsi.foundation/openrsi-physics/}}
\metadata[Code]{\url{https://github.com/OpenRSI-Foundation/openphysics-bench}}
\metadata[Tasks (gated)]{\url{https://huggingface.co/datasets/OpenPhysics-Bench/openphysics-bench}}

\begin{document}
\maketitle
\clearpage

\section{Introduction}
\label{sec:intro}

\begin{paperfigure}[!tbp]
  \centering
  \includegraphics[width=\linewidth]{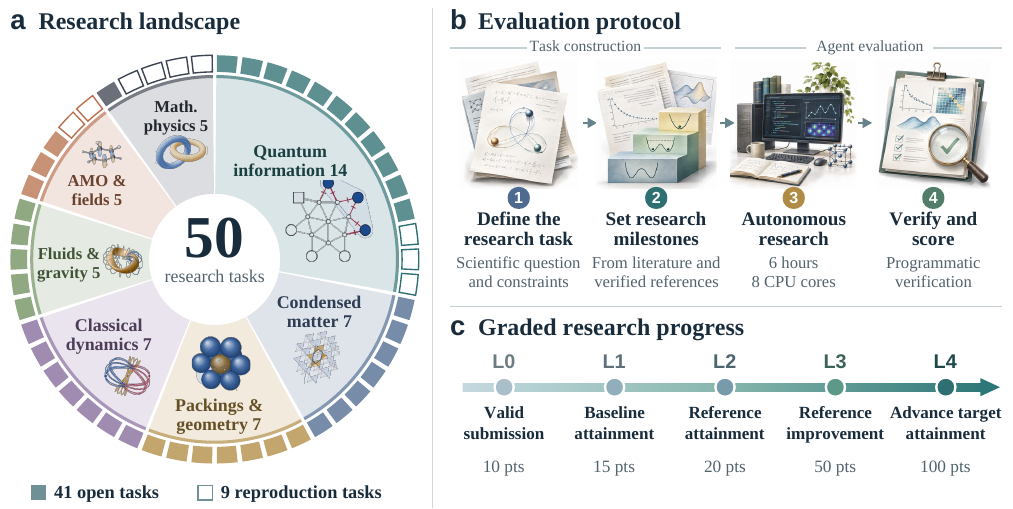}
  \caption{Overview of \bench{}. (a) Research landscape of 50 tasks across seven physics subdomains (filled: 41 open; outlined: nine reproduction). (b) Evaluation protocol, from task definition to programmatic verification. (c) The five research milestones (L0--L4), with standard score ceilings of 10, 15, 20, 50, and 100 points, respectively. Workflow illustrations are schematic.}
  \label{fig:overview}
\end{paperfigure}

Recent advances in AI agents have enabled increasingly autonomous scientific research~\citep{lu2024aiscientist,gottweis2026coscientist,feng2026autonomousmath}. Equipped with literature search, programming environments, and computational tools, these agents can explore candidate solutions and iteratively refine them over multiple hours~\citep{novikov2025alphaevolve,merrill2026terminalbench,rank2026posttrainbench}. Among scientific disciplines, physics offers a particularly compelling setting for studying these capabilities, with open problems ranging from discovering new physical constructions and tightening theoretical bounds to proving long-standing conjectures. Many of these problems are exceptionally difficult to solve, yet scientific progress can often be verified computationally. This raises a fundamental question: \textbf{to what extent can autonomous AI agents make scientific progress on open problems in physics?}

Recent studies have demonstrated the potential of AI to contribute to scientific discovery, from discovering new mathematical constructions and improving existing algorithms~\citep{fawzi2022alphatensor,romeraparedes2024funsearch,novikov2025alphaevolve,georgiev2025mathexploration} to advancing open mathematical problems through automated reasoning and formal proof search~\citep{feng2026autonomousmath,tsoukalas2026formalproofsearch}. Meanwhile, agent benchmarks have expanded from software engineering~\citep{jimenez2024swebench,merrill2026terminalbench} to increasingly complex research and engineering tasks, including machine learning research, scientific reproduction, and professional workflows~\citep{chan2025mlebench,wijk2024rebench,starace2025paperbench,rank2026posttrainbench,sun2026agentslastexam}. FrontierPhysics and Terminal-Bench-Science further extend this evaluation paradigm to end-to-end scientific research workflows~\citep{you2026frontierphysics,tbscience2026}. An emerging direction moves beyond the execution of scientific workflows to evaluate whether agents can advance the state of knowledge itself. Recent benchmarks explore this direction through open research problems in mathematics, machine learning, and theoretical science~\citep{epoch2026frontiermathopen,wang2026horizonmath,lyu2026fantasticml,li2026openproblembench}. We extend this line of research to the systematic evaluation of scientific progress across physics.

A central challenge in evaluating autonomous research on open problems is how to verify previously unseen results and measure scientific progress when the correct or optimal solution is unknown. To address this challenge, we introduce \bench{}, a benchmark of \val{nFull} research tasks across seven subdomains of physics, comprising \val{nOpenTasks} open research objectives and \val{nRepro} reproduction tasks (\cref{fig:overview}a). For each task, we define a scientific question and its constraints, establish research milestones based on existing scientific results, and equip agents with computational tools to conduct autonomous research. A programmatic verifier then evaluates the submitted evidence and assigns a score (\cref{fig:overview}b). The five milestones distinguish valid submissions (\ms{0}), attainment of a basic solution (\ms{1}), matching existing research results (\ms{2}), improving upon these results (\ms{3}), and achieving a predefined scientific advance (\ms{4}), as illustrated in \cref{fig:overview}c. To ensure problem quality and lower the risk of verifier-hacking, we conduct domain-expert review, adversarial verifier testing, and research trajectory audits.

Using \bench{}, we evaluate \val{nModels} agent configurations across \val{nRunsFmt} autonomous research runs, with a standard budget of six hours on eight CPU cores per task. Agents improve upon existing research results on \val{nTasksAnyL3} of the \val{nOpenTasks} open tasks. On \number\numexpr\val{nOpenTasks}-\val{nOpenNoL4}\relax{} tasks, they achieve the scientific advances set as research targets during benchmark construction. Agents are more successful at advancing existing results through rigorous proofs and certified computations than through new constructions or optimization. Among the six leading agents, 78\% of the tasks on which they improve existing research results see their first improvement within the first hour, suggesting the importance of identifying productive research directions early. We also observe substantial variation in research efficiency across agents, with only a moderate correlation between inference cost and benchmark performance.

Beyond benchmark performance, these experiments yield \val{funnel.novel} new scientific results identified through independent verification and literature comparison. These discoveries illustrate several ways in which autonomous agents can contribute to physics: extending established scientific records, transforming numerical observations into rigorous mathematical proofs, and constructing counterexamples to long-standing conjectures. Together, they demonstrate the potential of computationally verifiable open problems to serve as both a measure of AI research capabilities and a vehicle for scientific discovery. We release the benchmark, evaluation framework, expert review reports, and all \val{nRunsFmt} research trajectories to support future research on autonomous scientific discovery.

\section{\bench}
\label{sec:benchmark}

\subsection{Design principles and task suite}
\label{sec:principles}
\label{sec:suite}

The design of \bench{} is guided by the openness and scientific importance of the problems, as well as the feasibility of evaluating progress. The benchmark comprises \val{nFull} tasks across seven subdomains of physics, spanning classical problems such as kissing numbers~\citep{conway1999splag} and the Thomson problem~\citep{thomson1904structure}, as well as more recent research questions. The \val{nOpenTasks} open research objectives range from discovering new physical configurations and tightening theoretical bounds to rigorously certifying phenomena previously studied numerically. For each task, we select an established scientific result as the starting point for measuring further progress, which we call the research reference. This reference is fixed before evaluation. The remaining nine tasks evaluate the reproduction of established scientific results. \Cref{fig:task-atlas} presents all \val{nFull} tasks, grouped by physics subdomain, with scientific illustrations of their underlying systems and research objectives.

\begin{paperfigure}[p]
  \centering
  \includegraphics[width=\linewidth,height=.92\textheight,keepaspectratio]{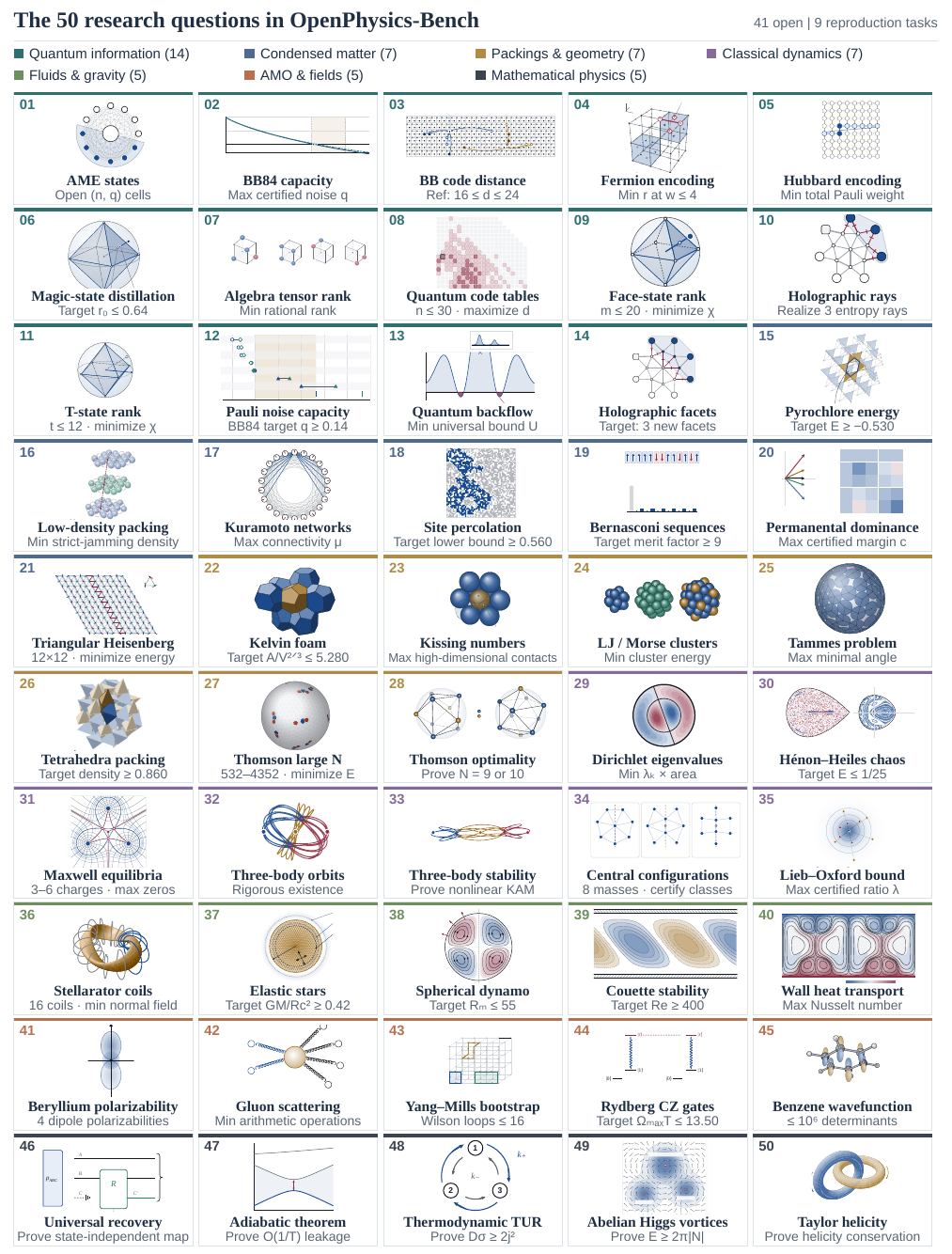}
  \caption{Research landscape of \bench{}: all \val{nFull} tasks grouped by physics subdomain. Each illustration depicts the physical system or mathematical object and its research objective.}
  \label{fig:task-atlas}
\end{paperfigure}

A key consideration in selecting these problems is whether scientific progress can be verified computationally. Depending on the nature of the problem, submitted results are evaluated through exact arithmetic, rigorous interval arithmetic, optimization certificates, SAT proofs, formal verification in Lean~4~\citep{demoura2021lean4,mathlib2020}, independent numerical recomputation, or randomized algebraic identity tests. \Cref{fig:suite}a shows the distribution of primary verification methods across the seven physics subdomains. The verifier serves both as an evaluation mechanism and as a research tool that agents can use to test and refine their solutions. Agents are free to choose their research methods, consult eligible scientific literature, and use open-source computational tools throughout their investigations.

To facilitate evaluation and agent development under smaller computational budgets, we provide two benchmark sets: \emph{Full}, comprising all \val{nFull} tasks, and \emph{Lite}, a subset of \val{nLite} tasks covering all seven subdomains. Lite contains \val{nLiteEasy} easy and \val{nLiteMedium} medium-difficulty tasks, selected based on empirical difficulty to meaningfully differentiate agent performance at a lower evaluation cost. Detailed task definitions and evaluation criteria are provided in Appendix~\ref{app:tasks}.

\subsection{Scoring}
\label{sec:scoring}

We measure scientific progress through discrete research milestones and a continuous scoring scale. As illustrated in \cref{fig:overview}c, the five milestones represent valid submission (\ms{0}), baseline attainment (\ms{1}), reference attainment (\ms{2}), reference improvement (\ms{3}), and advance target attainment (\ms{4}). Advance targets are established based on the scientific literature and mathematical or computational evidence, and assessed through expert review.

To quantify progress within each milestone, we map the verified task quantity $q$ to a standardized score through a task-specific function $\pi_T(q)$. The standard scoring schedule has three anchors: 0 at a predefined lower anchor, 20 for matching the research reference, and 100 for reaching the advance target. Intermediate scores are assigned monotonically, typically through linear interpolation. The final score is capped according to the attained milestone $\ell$:
\begin{equation}
  \begin{aligned}
  p &= \min\big(c_\ell,\ \pi_T(q)\big),\\
  (c_{\ms{0}},c_{\ms{1}},c_{\ms{2}},c_{\ms{3}},c_{\ms{4}}) &= (10,15,20,50,100).
  \end{aligned}
  \label{eq:points}
\end{equation}
For open tasks, scores above 20 require an improvement over the research reference, and full credit requires attainment of the advance target. Task-specific scoring schedules and milestone conditions are detailed in Appendix~\ref{app:points}.

Each run is scored based on its final eligible submission. We average scores across repeated runs within each task and compute the unweighted mean across tasks for the Full and Lite scores. Milestone counts are aggregated similarly, allowing us to characterize different levels of scientific progress beyond the aggregate score. \Cref{fig:suite}b illustrates the empirical difficulty of individual tasks based on their mean scores across the \val{nModels} evaluated agent configurations, grouped by their primary verification methods.

\begin{paperfigure}[!tbp]
  \centering
  \includegraphics[width=\linewidth]{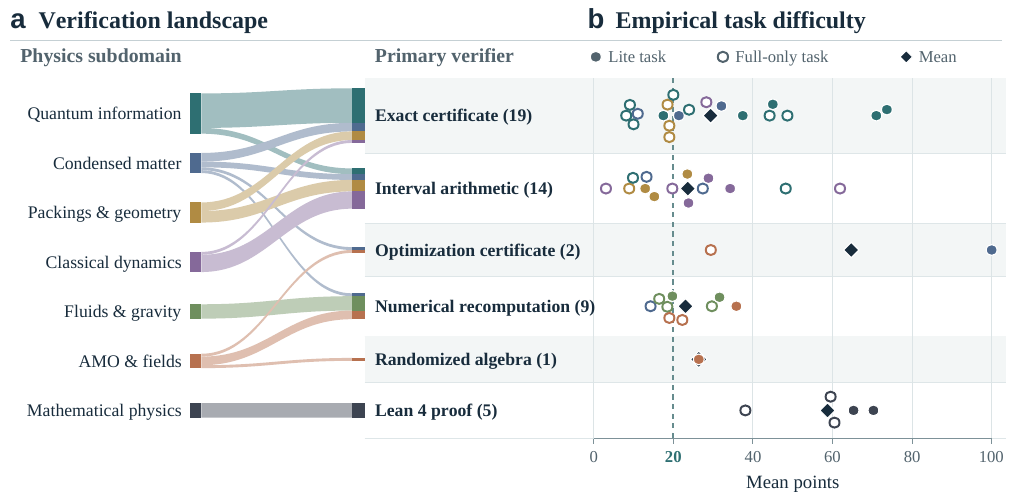}
  \caption{Verification methods and task difficulty in \bench{}. (a) The number of tasks connecting each physics subdomain to its primary verifier. (b) Mean task scores across the \val{nModels} configurations, grouped by verifier. Filled and open circles denote Lite and Full-only tasks; diamonds denote group means. Colors indicate subdomains, and the dashed line marks the 20-point reference.}
  \label{fig:suite}
\end{paperfigure}

\subsection{Anatomy of a task}
\label{sec:anatomy}

Each task provides the agent with a formalized research question, its scientific context and frozen reference, the evaluation criteria, and a programmatic verifier. Depending on the research objective, the task may also include relevant numerical data, published constructions, or a formal theorem statement. These materials define the scientific objective and the evidence required to establish progress, while leaving the choice of research methodology to the agent. The task packages follow the Harbor format~\citep{harborframework2026} and support existing agent harnesses such as Codex CLI and Claude Code. During evaluation, submitted results are independently checked using the original verifier in a clean environment.

\Cref{fig:task-bb360} illustrates this process through the problem of certifying the distance of the $[[\val{bb360.n},\val{bb360.k}]]$ bivariate bicycle quantum code. The research objective is to determine the minimum weight of a nontrivial logical operator in the code, whose structure is illustrated in \cref{fig:task-bb360}a. At the time of the literature freeze, the numerical upper bound was $d\leq\val{bb360.ub}$ and the publicly certified lower bound was $d\geq\val{bb360.lb}$~\citep{bravyi2024bbcodes,certify2026bb360}. These bounds establish the research reference, with milestones defined by progressively tightening the certified interval (\cref{fig:task-bb360}b).

To improve these bounds, agents can construct logical operators and produce machine-checkable LRAT proofs for the corresponding SAT encoding~\citep{cruzfilipe2017lrat,tan2021cakelpr}. As shown in \cref{fig:task-bb360}c, four independently conducted agent runs establish the exact distance $d=\val{bb360.exact}$ by certifying both bounds, exceeding the predefined L4 requirements. This example illustrates how an open research objective is translated into verifiable milestones and how autonomous investigation can lead to a rigorous scientific result.

\begin{paperfigure}[!tbp]
  \centering
  \includegraphics[width=\linewidth]{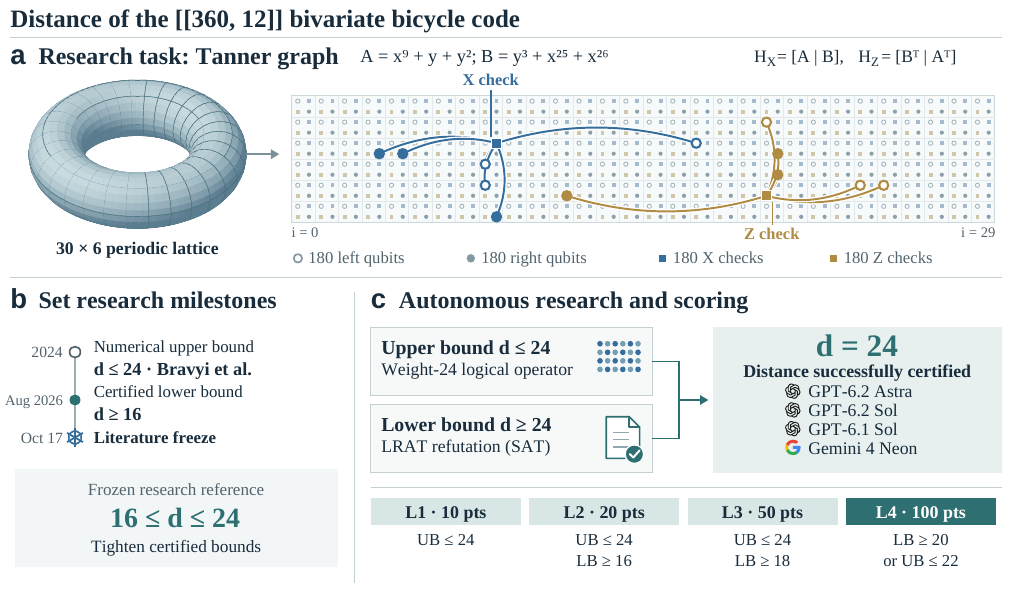}
  \caption{Certifying the distance of the $[[360,12]]$ bivariate bicycle quantum code. (a) Periodic indexing and Tanner graph with one $X$ and one $Z$ check highlighted. (b) The frozen research reference, $16\le d\le24$. (c) A weight-24 logical operator and a machine-checkable LRAT proof establish the exact distance $d=24$ in \val{bb360.formalProofs} official runs. Task-specific milestone scores and conditions use the verified upper (UB) and lower (LB) bounds; L2 and L3 require both conditions, while either suffices for L4.}
  \label{fig:task-bb360}
\end{paperfigure}

\section{Validating open scientific tasks}
\label{sec:validity}

Evaluating autonomous research on open problems requires careful validation of both the scientific tasks and the evaluation process. Building on the task-validation principles of Terminal-Bench~\citep{merrill2026terminalbench}, we adopt three complementary approaches: domain-expert review, adversarial verifier testing, and research trajectory audits.

\subsection{Domain-expert review}
\label{sec:review}
\label{sec:curation}

We collect candidate problems from the scientific literature, existing collections of open problems, and contributions from physicists. During benchmark development, we conduct pilot agent runs to assess research scope, refine problem formulations, and identify potential issues with the evaluation criteria. We exclude 48 problems with limited scientific significance, insufficient room for research progress, or unreliable verification mechanisms.

A total of 43 domain experts review the scientific formulation, research references, advance targets, verification criteria, and representative agent results, with AI assistance permitted. All \val{nFull} tasks receive written expert feedback, including \val{nReviewReports} formal review reports. Revision requests include incorporating stronger results from the literature, refining numerical tolerances, and strengthening verification criteria to better reflect the underlying scientific objectives. We apply the revisions to the affected problems and release the expert review reports alongside the benchmark.

\subsection{Adversarial verifier testing}
\label{sec:adversarial}

A reliable verifier for an open problem must recognize valid scientific advances even when the optimal solution is unknown. We use established solutions and constructions as positive controls and deliberately invalid or adversarial submissions as negative controls. These tests examine whether the verifier correctly captures the scientific constraints, accepts equivalent solutions, and prevents reward hacking by agents.

All \val{nFull} tasks undergo adversarial verifier testing by a domain-expert physicist. Our regression test suites comprise \val{nFixtures} cases, including \val{nFixturesBad} invalid or adversarial submissions designed to test the robustness of the verifiers. Identified failures are retained as regression tests following correction. For example, in the spherical dynamo problem, verifier testing led to a refinement of the numerical criteria to distinguish genuine improvements in the dynamo threshold from differences attributable to numerical resolution. In the plane Couette stability problem, verification criteria were refined to correctly recognize valid positive semidefinite certificates. Additional case studies are provided in Appendix~\ref{app:validation-discovery-evidence}.

\subsection{Research trajectory audits}
\label{sec:integrity}

While programmatic verification establishes the validity of submitted results, research trajectories provide evidence of how these results were obtained. We audit agents' use of scientific literature and computational tools, adherence to task constraints, verifier integrity, and model identity. Each task specifies a literature cutoff, and the audits examine whether reported advances were independently established. Results identified as violating the evaluation protocol are excluded, with scores based on the latest submission before the violation. Scientific advances reported in Section~\ref{sec:beyond} undergo independent re-verification and literature comparison, complemented by domain-expert review.

\FloatBarrier
\section{Experiments and results}
\label{sec:experiments}
\label{sec:results}

\subsection{Experimental setup}
\label{sec:setup}

We evaluate \val{nModels} model--harness configurations on \bench{}. Each model is paired with its native coding harness where available, including Codex CLI, Claude Code, Antigravity CLI, and Grok Build. Agents operate at their highest available reasoning settings, with access to web search and general terminal environments. Each agent independently investigates a research problem with a standard budget of six hours, eight CPU cores, and 30\,GB of memory. To assess run-to-run variability, we conduct three independent runs per task for GPT-6.1 Sol and Hy4, and one run per task for the remaining configurations, yielding a total of \val{nRunsFmt} autonomous runs. We evaluate scientific progress using the scoring framework described in Section~\ref{sec:scoring} and record token consumption and API-equivalent inference costs to study research efficiency. Detailed agent configurations and evaluation protocols are provided in Appendix~\ref{app:models}.

\subsection{Overall performance}
\label{sec:main-results}

\Cref{fig:leaderboard} presents the performance of all \val{nModels} agent configurations on \bench{}. GPT-6.2 Astra achieves the highest Full score of \val{m.astra.full}, followed by GPT-6.2 Sol (\val{m.sol62.full}) and Claude Fable~5.2 (\val{m.fable.full}). The top ten configurations are all from OpenAI, Anthropic, and Google, with scores above 30, while the remaining configurations score below 28. Within individual model families, newer and more capable variants generally achieve higher scores. For instance, GPT-6.2 Sol outperforms GPT-6.1 Sol by 5.0 points, and MiniMax M4 outperforms MiniMax M3.1 Flash by 8.8 points. The substantial performance differences across and within model families demonstrate the ability of \bench{} to distinguish the research capabilities of contemporary AI agents.

\begin{paperfigure}[!tbp]
  \centering
  \includegraphics[width=\linewidth]{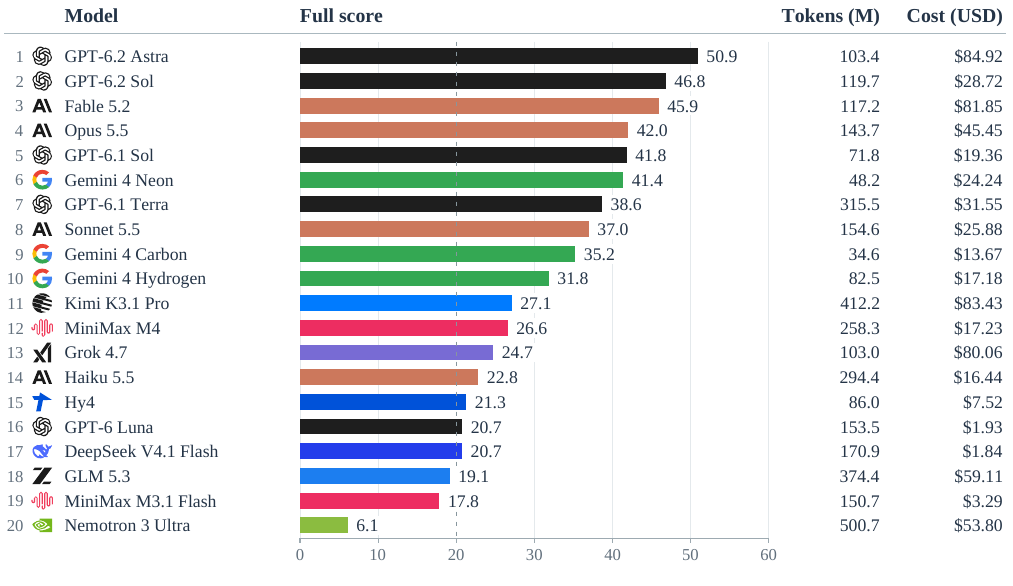}
  \setlength{\abovecaptionskip}{4pt}
  \caption{Full benchmark performance of all \val{nModels} configurations. Bars show mean points across \val{nFull} tasks; the dashed line marks the standard 20-point reference. Token counts (including cached inputs) and API-equivalent costs are averaged per task.}
  \label{fig:leaderboard}
\end{paperfigure}

\subsection{Research efficiency over time and cost}
\label{sec:cost}
\label{sec:budget}

\Cref{fig:time-cost}a illustrates how research progress evolves over time for the six leading agent configurations across \val{snapshotTaskCommon} common tasks. Most progress occurs within the first two hours, with diminishing returns from extended investigation. However, agents exhibit substantially different research dynamics. GPT-6.2 Astra achieves \val{snapshotAstraFirstHourPct}\% of its six-hour score within the first hour, whereas Gemini~4 Neon improves from \val{snapshotNeonOne} to \val{snapshotNeonSix} points over the same six-hour budget. These differences highlight the importance of long-horizon evaluation in assessing the research capabilities of different agents.

\begin{paperfigure}[!tbp]
  \centering
  \includegraphics[width=\linewidth]{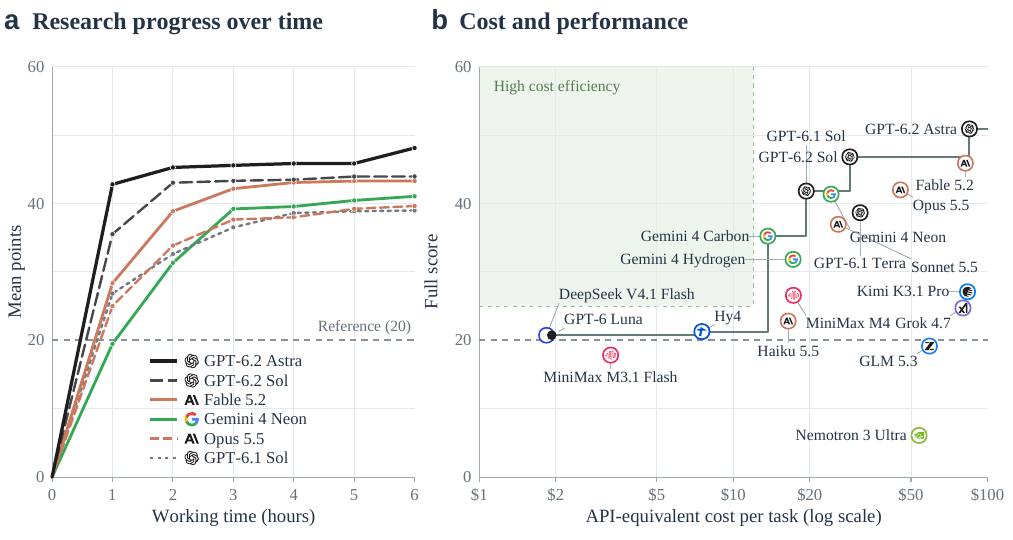}
  \caption{Research progress over time and cost. (a) Current mean points at hourly checkpoints for six configurations on \val{snapshotTaskCommon} common tasks (\val{snapshotRunsCommon} eligible runs). (b) Full scores against API-equivalent cost per task (log scale); the staircase marks the cost--performance frontier, and the green region marks costs of at most \$12 and scores of at least 25 points. Dashed horizontal lines mark the 20-point reference.}
  \label{fig:time-cost}
\end{paperfigure}

\Cref{fig:time-cost}b reveals substantial variation in research performance relative to inference cost, with a moderate correlation between the two (Spearman's $\rho=\val{costSpearman}$). GPT-6.2 Sol achieves \val{m.sol62.full} points at \$\val{m.sol62.costtaskCents} per task, offering competitive performance at approximately one-third of the cost of GPT-6.2 Astra. Gemini~4 Carbon achieves \val{m.carbon.full} points at \$\val{m.carbon.costtaskCents} per task, while DeepSeek~V4.1 Flash reaches \val{m.deepseek.full} points at only \$\val{m.deepseek.costtaskCents} per task. Notably, none of the evaluated agents achieves a score of at least 25 at a cost below \$12 per task, suggesting substantial room for improving the cost-efficiency of autonomous scientific research.

\subsection{Research bottlenecks}
\label{sec:which-problems}

\Cref{fig:research-bottlenecks}a reveals substantial differences in research progress across different types of scientific objectives. Agents improve upon the research reference (\ms{3}+) in \val{rate.certified.L3}\% of certified computation evaluations and \val{rate.proof.L3}\% of proof evaluations, compared with \val{rate.construction.L3}\% for construction and \val{rate.optimization.L3}\% for optimization. Optimization tasks are particularly challenging, with only \val{rate.optimization.L4}\% of evaluations reaching the predefined advance target (\ms{4}). These results suggest that current AI agents are more effective at advancing problems involving rigorous proof and certified computation than those requiring the discovery of new constructions or improved configurations.

\begin{paperfigure}[!tbp]
  \centering
  \includegraphics[width=\linewidth]{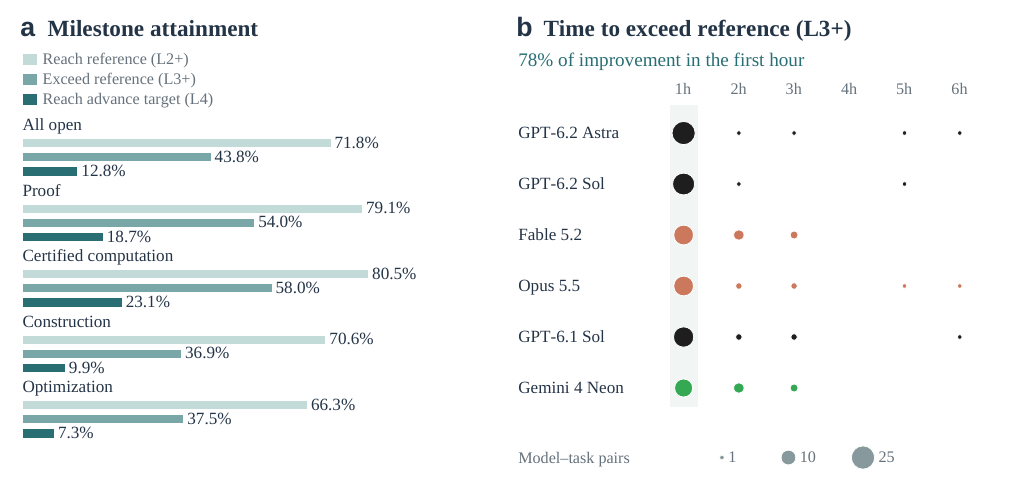}
  \caption{Research progress across objectives and time. (a) Milestone attainment on 40 non-formalization open tasks, averaged over configurations and tasks; categories overlap. (b) Hour of first reference improvement among the six leading configurations. Of 239 eligible model--task pairs, 150 exceed the reference in at least half of their repetitions; 78\% of these first do so within the first hour. Bubble area denotes the number of pairs.}
  \label{fig:research-bottlenecks}
\end{paperfigure}

\Cref{fig:research-bottlenecks}b examines when agents first improve upon the research reference. Among the six leading configurations, 150 model--task pairs surpass the reference in at least half of their runs. Of these, 78\% first reach this threshold within the first hour, while only 11\% do so between the third and sixth hours. This concentration of early breakthroughs suggests that identifying productive research directions is particularly important for successful autonomous scientific research.

\subsection{Research strategies}
\label{sec:research-strategies}

The public trajectories illustrate how agents explore the same research objective (\cref{fig:agent-research-process}). On the quantum error-correcting code task, Claude Opus~5.5 focuses on simulated annealing with symmetry-preserving Clifford transformations and a low-weight syndrome-collision objective. GPT-6.2 Astra additionally explores binary modules, symmetric weight enumerators, and Hermitian constructions. Kimi~K3.1 Pro explores several construction families and exact local neighborhoods, ultimately attaining the reference. The three traces reveal distinct choices of research direction under a shared six-hour budget. A domain reviewer independently recomputed all 36 codes submitted by Claude Opus~5.5; exact checks cover six additional entries first found by GPT-6.2 Astra.

\begin{paperfigure}[!tbp]
  \centering
  \includegraphics[width=\linewidth]{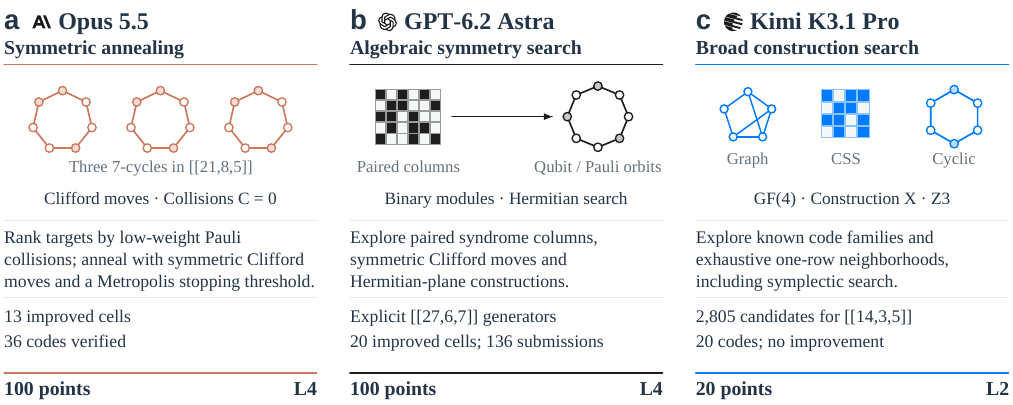}
  \caption{Research strategies on the quantum error-correcting code task. (a) Claude Opus~5.5 uses symmetry-preserving Clifford annealing to improve 13 table entries. (b) GPT-6.2 Astra explores algebraic symmetry and Hermitian constructions, improving 20 entries. (c) Kimi~K3.1 Pro explores diverse code families and local neighborhoods, reaching the reference. All three runs use the same six-hour budget. Improvements are measured against the historical code table of each run.}
  \label{fig:agent-research-process}
\end{paperfigure}

\section{Scientific discoveries}
\label{sec:beyond}

Across all evaluated configurations, agents improve upon existing research results on \val{nTasksAnyL3} of the \val{nOpenTasks} open tasks. To what extent do these improvements translate into genuine advances in physics?

To answer this question, we consolidate related agent submissions into distinct scientific results and conduct further verification and literature comparison. Separate AI agents independently validate submitted constructions, computations, and proofs using separately implemented checks outside the original task verifiers. Domain-expert review complements this verification. Independent verification confirms \val{funnel.independent} of the \val{funnel.objects} documented research results. Literature comparison identifies \val{funnel.novel} of these results as new. \Cref{fig:discoveries} illustrates four representative results arising from autonomous research on \bench{}.

\begin{paperfigure}[!tb]
  \centering
  \includegraphics[width=\linewidth]{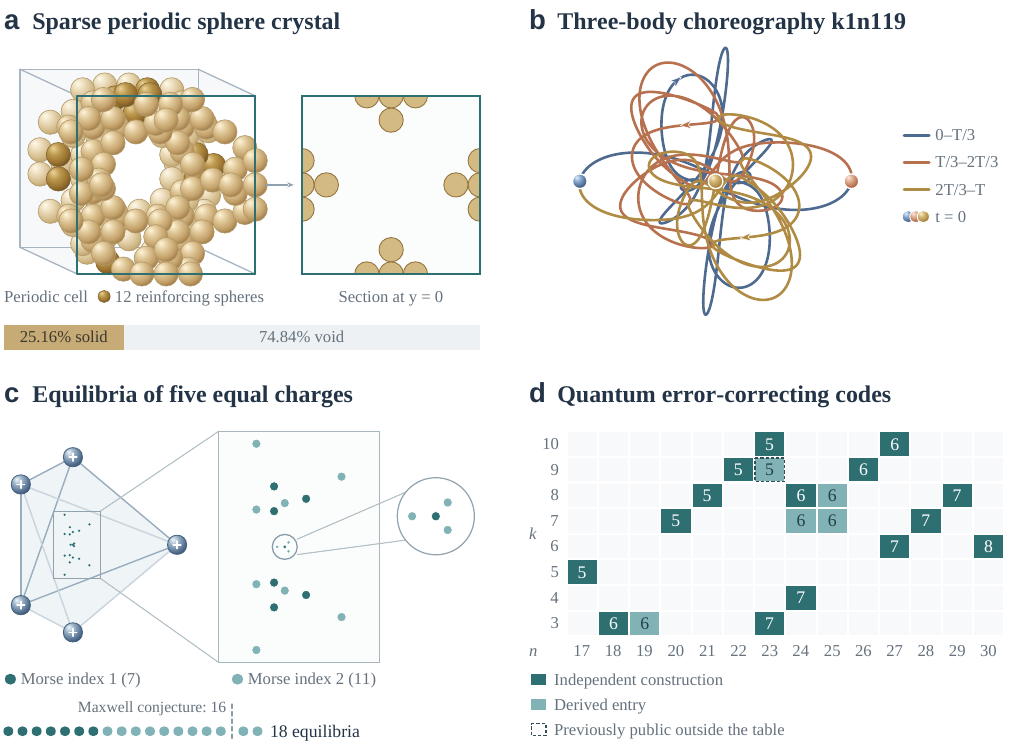}
  \caption{Scientific results from official benchmark runs. (a) A periodic packing of 134 spheres at density $0.2516$, with jamming certified on the period lattice and tested supercells. (b) The three-body choreography \texttt{k1n119}, with an independently verified existence certificate; novelty remains unconfirmed. (c) Five equal positive charges with at least 18 independently certified nondegenerate equilibria, exceeding Maxwell's conjectured count of 16; larger counts are known for unequal charges. (d) Improved quantum code-table entries, colored by independent construction or derivation; numerals denote achieved distances; the outlined entry was already public. Of \val{d6.cells} improvements, \val{d6.novel} are new and \val{d6.closed} establish optimal distances.}
  \label{fig:discoveries}
\end{paperfigure}

The first concerns the minimum density of strictly jammed sphere packings. \citet{torquato2007tunneled} conjectured that the lowest density of strictly jammed identical-sphere packings is approximately 0.4937. During benchmark development, a pilot agent constructs a 22-sphere packing at density 0.4525, with strict jamming on every finite periodic cover established by an independently reproduced exact all-phase proof. In official runs, an agent constructs a periodic packing containing \val{d7.lowN} identical spheres per unit cell at a density of only \val{d7.lowDensity} (\cref{fig:discoveries}a), substantially below the conjectured minimum. Strict jamming is certified on the period lattice and tested supercells.

In classical dynamics, agents obtain computer-assisted existence proofs for periodic orbits of the Newtonian three-body problem originally discovered through numerical simulations~\citep{suvakov2013three}. In particular, independent interval-arithmetic verification establishes the existence of all six orbits previously identified as numerically unreliable by \citet{li2014stability}. Agents also identify a candidate new three-body choreography with a scale-invariant period of approximately \val{d10.choreographyPeriod}, whose existence is independently certified (\cref{fig:discoveries}b).

In electrostatics, Maxwell conjectured that the number of equilibrium points generated by $n$ point charges is at most $(n-1)^2$. An agent constructs a triangular bipyramid of five equal positive charges with at least 18 nondegenerate equilibrium points, exceeding the conjectured bound of 16 (\cref{fig:discoveries}c). All 18 equilibria are independently certified using rigorous interval arithmetic. This result extends known violations of Maxwell's bound to a configuration of equal charges.

In quantum information, agents improve the minimum-distance lower bounds of \val{d6.cells} entries in Grassl's tables of quantum error-correcting codes~\citep{grassl_codetables}, each by one unit of distance (\cref{fig:discoveries}d). Among these improvements, \val{d6.novel} are assessed as novel, and \val{d6.independent} arise from independent code constructions. In seven cases, the improved lower bound matches the known upper bound, establishing the optimal code distance. These results demonstrate how autonomous agents can extend established scientific databases through the systematic discovery and verification of new constructions.

Additional scientific results and their verification are presented in Appendix~\ref{app:discovery-claims}.

\section{Related work}
\label{sec:related}

The evaluation of AI agents has evolved from software engineering and tool use~\citep{jimenez2024swebench,merrill2026terminalbench} toward increasingly complex, long-horizon tasks. MLE-bench, RE-Bench, PaperBench, and PostTrainBench evaluate agents on machine learning engineering, research, and paper reproduction~\citep{chan2025mlebench,wijk2024rebench,starace2025paperbench,rank2026posttrainbench}. ALE-Bench and AlgoTune further evaluate agents' ability to improve existing algorithms and implementations~\citep{imajuku2025alebench,press2025algotune}, while Agents' Last Exam extends agent evaluation to economically valuable professional workflows~\citep{sun2026agentslastexam}.

Scientific benchmarks have similarly progressed from knowledge-intensive question answering~\citep{rein2023gpqa,phan2025hle} to research-level scientific reasoning and computation. TPBench, CritPt, and TheoPhysEval evaluate increasingly challenging theoretical physics problems~\citep{chung2025tpbench,zhu2025critpt,chandra2026theophyseval}, while SciCode evaluates scientific programming~\citep{tian2024scicode}. Recent benchmarks, including PRL-Bench, Terminal-Bench-Science, and FrontierPhysics, extend evaluation to broader scientific research workflows~\citep{miao2026prlbench,tbscience2026,you2026frontierphysics}. In particular, FrontierPhysics evaluates end-to-end physics research through deterministic verification of computational results and expert-designed rubrics for scientific manuscripts.

A closely related direction is the evaluation of AI agents on open research problems. FrontierMath: Open Problems and HorizonMath investigate mathematical discovery through computationally verifiable research questions~\citep{epoch2026frontiermathopen,wang2026horizonmath}. OpenProblemBench evaluates unresolved questions in mathematics and theoretical physics through independent agent judges~\citep{li2026openproblembench}. FantasticML evaluates advances on open machine learning research questions through expert-verified comparisons with competing published methods~\citep{lyu2026fantasticml}. \bench{} focuses on programmatically verifiable progress across open problems in physics, combining established scientific references, graded research milestones, and independent assessment of scientific discoveries.

\section{Discussion and outlook}
\label{sec:discussion}

\bench{} provides a framework for evaluating autonomous AI research through verifiable progress on open problems in physics. Our experiments demonstrate that contemporary AI agents can contribute to scientific research by establishing stronger theoretical bounds, discovering new constructions, and turning numerical observations into rigorous proofs. The differences in performance across research objectives suggest that identifying productive research directions and developing effective construction and optimization strategies remain important challenges for future research agents.

As AI agents advance existing research records, the scientific frontier itself evolves. We envision \bench{} as a continually expanding benchmark, developed in collaboration with physicists to incorporate new open problems and updated research references. Extending this evaluation framework to experimental physics and autonomous problem formulation would further broaden the scope of AI-driven scientific discovery. We hope that \bench{} will serve both as a benchmark for autonomous AI research and as a platform for advancing physics itself.

\bibliographystyle{plainnat}
\section*{Author contributions}

Authors are grouped by role, with manuscript-specific author ordering.

\textbf{Core team}, built and ran the benchmark and wrote the paper: Yixiong Chen, Yue Ma, Shujia Liang, Bo Liu, Yichen Feng, Xinyi Bai, Yitong Li, Xinyang Han, Yuetai Li, Cara Li, Yiyou Sun, Sunan Xiang, Weichen Zhang, Zhuofeng Li.

\textbf{Problem authors} ($^{\ast}$), proposed or recommended specific problems: Bartłomiej Czech, Xiaoyan Fan, Huanhai Zhou.

\textbf{Expert reviewers} ($^{\dagger}$), reviewed problem statements, record lines and scoring in their field, and for many problems the agents' results: Xiaoyan Fan, Huanhai Zhou, Uday Singh, Huta Banjade, Somnath Das, Kenneth Shum, Yunlin Peng, Kangkai Liang, Jionghao Wang, Kaouther Tlili, Liangchen Yan, Chenzhuo Xue, Yixian Chen, Hodjat Mariji, Yufeng Wang, Yuan He, Xiao Huang, Ke Lin, Ru Wang, Jinduo Zhang, Morteza Ahmadi, Lakhan Bainsla, Shizai Chu, Sergei Dyda, Paul Escapil-Inchauspé, Chao Han, Kangqiao Liu, Nisha Sheoran, Khuram Walayat, Chongyuan Xu, Saiyang Zhang, Chengqi Zhang, Zehong Zhao, Min Chen, Xiao Cui, Chan Li, Xinge Liu, Zheng Miao, Shang Wang, Fu Xu, Lida Xu, Zhongyi Yang, Allen Zang, Minhan Gao, Fubin Yan, Ruxuan Dong, Jingxu Xie.

\textbf{Review sponsor (AfterQuery)} ($^{\ddagger}$), sponsored the expert review of dozens of problems: Liheng Lai, Anthony Qin, Yifan Wang, Ted Rothschild, Anwesha Mishra, Rudra Bharat, Muktahal Birring.

\textbf{Advisory committee} ($^{\S}$), advised on the direction of the project or gave concrete guidance on specific results: Shang Wang, Robert S. MacKay, Radha Poovendran, Péter Kránitz, Alan Yuille.

Task-specific contributions are attributed in the review records. Kr\'anitz and Czech are also authors of the references for Tasks~15 and~14, respectively. The written result reviews for Task~15 are by Chenzhuo Xue, Shizai Chu, Lakhan Bainsla, and Jionghao Wang; Task~14 received Czech's scientific assessment alongside the programmatic facet checks.

\section*{Acknowledgements}
We thank Google DeepMind, NVIDIA, Moonshot AI, MiniMax and Tencent for providing model access and API support. We thank AfterQuery for supporting the expert review process.

\bibliography{main}

\clearpage
\beginappendix
\section{Task specifications and scoring}
\label{app:tasks}
\label{app:task-datasheet}

\Cref{tab:task-datasheet} lists the \val{nFull} Full tasks with their research objectives, reference sources, verification methods, and Lite membership. Task types are proof (P), construction (C), optimization (O), counterexample (X), certified computation (K), formalization (F), and other computation (N). Verification methods are exact algebra (Ex), interval or rigorously bounded arithmetic (IA), numerical recomputation (Num), SAT solving with LRAT proof checking (LRAT), and Lean. The gluon amplitude task uses randomized identity tests over exact fields. Reference provenance is the literature (Lit.), including papers and preprints; publicly archived tables or constructions (Public); unpublished references of the benchmark authors (Internal) or a combination with the literature (Mixed); the re-evaluated Kelvin foam reference (Re-eval.); the open formalization objective (Formal.); an author-proved reproduction rung (Rung); or a reference defined by the task protocol (Task-def.). Review markers denote a written expert report for the task lineage (W) and public changes resulting from review (P). The complete task statements, verifiers, regression fixtures, and package fingerprints are released with the dataset and the benchmark repository.

{\scriptsize
\setlength{\tabcolsep}{2.4pt}
\begin{longtable}{@{}r>{\raggedright\arraybackslash}p{0.29\linewidth}ccl>{\raggedright\arraybackslash}p{0.075\linewidth}>{\raggedright\arraybackslash}p{0.205\linewidth}lll@{}}
\caption{Specifications of the \val{nFull} Full tasks, grouped by subdomain. Lite gives membership and tier (E easy, M medium). Score R marks reproduction-scored tasks and S milestone-only points. Type, Method, Ref.\ (reference provenance) and Review use the abbreviations of \cref{app:tasks}. Reference sources link to the cited record where a URL is available; \emph{Benchmark authors} marks unpublished references produced during task construction, several of them in pilot agent runs. Cutoff is the literature cutoff of the task.}\label{tab:task-datasheet}\\
\toprule
No. & Task and research objective & Lite & Score & Type & Method & Reference sources & Ref. & Cutoff & Review \\
\midrule
\endfirsthead
\toprule
No. & Task and research objective & Lite & Score & Type & Method & Reference sources & Ref. & Cutoff & Review \\
\midrule
\endhead
\bottomrule
\endfoot
\multicolumn{10}{@{}l}{\textit{Quantum information \& codes}} \\
1 & Absolutely maximally entangled states in open cells of the AME table & M & R & C & Ex & \href{\detokenize{https://arxiv.org/abs/2608.05781}}{S. Bevins 2026}; \href{\detokenize{https://doi.org/10.1109/ISIT.2015.7282626}}{M. Grassl 2015}; \href{\detokenize{https://huberfe.github.io/ame.html}}{F. Huber} & Public & 2026-07-31 & P \\
2 & Positive quantum capacity of the BB84 and 2-Pauli channels at higher noise & E &  & C, O & Ex & \href{\detokenize{https://arxiv.org/abs/2605.09138}}{A. Agarwal 2026}; \href{\detokenize{https://arxiv.org/abs/2610.24944}}{Y. Huang 2026} & Lit. & 2026-11-01 & W, P \\
3 & Distance bounds for the bivariate bicycle code [[360,12]] &  & S & P, C, K & LRAT, Ex & \href{\detokenize{https://doi.org/10.1038/s41586-024-07107-7}}{S. Bravyi 2024}; \href{\detokenize{https://github.com/05oz/certify}}{D. Kirtchakov 2026} & Public & 2026-10-17 & W, P \\
4 & Local fermion-to-qubit encodings on the cubic lattice: fewest qubits per mode at Pauli weight 4 & E &  & C, O & Ex & \href{\detokenize{https://arxiv.org/abs/2101.10735}}{C. Derby 2021} & Lit. & 2026-11-26 & W, P \\
5 & Hubbard model encoding: minimum total Pauli weight without ancillas &  &  & C, O & Ex & Benchmark authors 2026; \href{\detokenize{https://doi.org/10.1021/acs.jctc.6c01412}}{G. Yang 2026} & Internal & 2026-11-04 & W, P \\
6 & Distilling noisy T-type magic states below the Bravyi-Kitaev threshold &  & S & C, O & Ex & \href{\detokenize{https://doi.org/10.1103/PhysRevA.71.022316}}{S. Bravyi 2005} & Lit. & 2026-10-31 & W, P \\
7 & Bilinear complexity of physics algebras: tensor rank of multiplication &  &  & C, O & Ex & \href{\detokenize{https://arxiv.org/abs/2608.16649}}{H. Jain 2026}; \href{\detokenize{https://doi.org/10.1016/j.laa.2022.08.012}}{K. K. Bari 2022}; \href{\detokenize{https://arxiv.org/abs/2506.13242}}{J.-G. Dumas 2025}; Benchmark authors 2026 & Mixed & 2026-11-03 & W, P \\
8 & Better qubit stabilizer codes for open cells of the code table &  &  & C & Ex & \href{\detokenize{https://www.codetables.de/}}{M. Grassl} & Public & 2026-11-01 & W, P \\
9 & Stabilizer rank of many copies of the face magic state &  & R & C, O & Ex & \href{\detokenize{https://arxiv.org/abs/2610.17500}}{S. Bevins 2026} & Lit. & 2026-11-01 & W, P \\
10 & Graph realizations of three six-party ``mystery'' entropy rays & E & R & C, O & Ex & \href{\detokenize{https://doi.org/10.5281/zenodo.22020364}}{A. M. Fletcher 2026} & Lit. & 2026-10-31 & W, P \\
11 & Stabilizer rank of many copies of the T state &  &  & C, O & Ex & \href{\detokenize{https://doi.org/10.1103/PhysRevX.6.021043}}{S. Bravyi 2016}; \href{\detokenize{https://doi.org/10.22331/q-2021-12-20-606}}{H. Qassim 2021}; \href{\detokenize{https://doi.org/10.4230/LIPIcs.TQC.2022.5}}{A. Kissinger 2022} & Lit. & 2026-11-01 & W, P \\
12 & Certified capacity at substantially higher Pauli noise &  &  & P, C, K & IA, Lean, Num & \href{\detokenize{https://arxiv.org/abs/2610.24944}}{Y. Huang 2026}; \href{\detokenize{https://github.com/BakeLab/Epi-results/tree/main/mathematics/quantum-capacity}}{BakeLab 2026} & Lit. & 2026-11-06 & W, P \\
13 & Improve a universal upper bound on quantum backflow &  &  & P, K & IA & \href{\detokenize{https://doi.org/10.1038/s41534-023-00739-z}}{D. Trillo 2023} & Lit. & 2026-11-07 & W, P \\
14 & New facets of the seven-party holographic entropy cone & E &  & P, K & Ex & \href{\detokenize{https://doi.org/10.1007/JHEP09(2015)130}}{N. Bao 2015}; \href{\detokenize{https://doi.org/10.1007/JHEP01(2023)101}}{B. Czech 2023}; \href{\detokenize{https://doi.org/10.21468/SciPostPhys.17.3.084}}{B. Czech 2024} & Lit. & 2026-11-02 & P \\
\multicolumn{10}{@{}l}{\textit{Condensed matter \& statistical physics}} \\
15 & Rigorous lower bound for the pyrochlore Heisenberg antiferromagnet &  &  & P, K & IA, Ex & \href{\detokenize{https://doi.org/10.1515/zna-2026-0009}}{P. Kránitz 2026} & Lit. & 2026-11-03 & W, P \\
16 & Lowest-density strictly jammed packings of equal spheres (and disks) & M &  & X, C, O & Ex & \href{\detokenize{https://doi.org/10.1063/1.2802184}}{S. Torquato 2007}; \href{\detokenize{https://doi.org/10.1063/1.1633647}}{A. Donev 2004}; Benchmark authors 2026 & Mixed & 2026-11-03 & W, P \\
17 & Dense Kuramoto networks that do not synchronize &  &  & X, C, O & IA & \href{\detokenize{https://arxiv.org/abs/2610.21271}}{K. P. O’Keeffe 2026}; Benchmark authors 2026 & Internal & 2026-11-03 & W, P \\
18 & Rigorous lower bound for the site percolation threshold of the square lattice & E &  & P, K & Ex & \href{\detokenize{https://doi.org/10.1002/(SICI)1098-2418(199605)8:3\%3C199::AID-RSA4\%3E3.0.CO;2-T}}{J. van den Berg 1996}; \href{\detokenize{https://github.com/Kaust-a-laut/kaust-a-laut.github.io/tree/main/results/z2-site-lower-bound-0.5567}}{C. Ashton (Kaust-a-laut) 2026} & Lit. & 2026-11-03 & W, P \\
19 & Low-autocorrelation sequences in the Bernasconi model &  &  & C, O & Ex & \href{\detokenize{https://arxiv.org/abs/2607.09688}}{B. Pšeničnik 2026}; \href{\detokenize{https://doi.org/10.1016/j.dsp.2025.105316}}{B. Pšeničnik 2025} & Lit. & 2026-11-05 & W, P \\
20 & Quantitative permanental dominance on real rank-two Gram matrices & E &  & P, K & Ex & Benchmark authors 2026; \href{\detokenize{https://yair-lavi.com/mincs-list/problem-2/}}{Y. Lavi}; \href{\detokenize{https://github.com/blueberryvertigo/permanent-on-top-rank-two}}{liqsweep 2026} & Task-def. & 2026-11-06 & W, P \\
21 & Triangular-lattice Heisenberg antiferromagnet, 12x12 open cluster: lowest MPS energy at bond dimension 1024 &  &  & C, O & Num & \href{\detokenize{https://doi.org/10.1103/nh89-6jmf}}{M. S. Moss 2025}; \href{\detokenize{https://doi.org/10.1126/science.adg9774}}{D. Wu 2024} & Lit. & 2026-11-10 & W, P \\
\multicolumn{10}{@{}l}{\textit{Packings, foams \& spherical geometry}} \\
22 & The Kelvin problem: equal-volume foams with less surface area &  &  & C, O & Ex & \href{\detokenize{https://doi.org/10.1080/09500839408241577}}{D. Weaire 1994}; \href{\detokenize{https://doi.org/10.1080/10586458.2011.565233}}{É. Oudet 2011}; Benchmark authors 2026 & Re-eval. & 2026-11-02 & W, P \\
23 & Kissing numbers in dimensions 5--11: find more touching spheres &  &  & C, O & Ex & \href{\detokenize{https://doi.org/10.1007/BF01442667}}{A. Korkine 1877}; \href{\detokenize{https://doi.org/10.1007/BF01201341}}{H. F. Blichfeldt 1935}; \href{\detokenize{https://doi.org/10.4153/CJM-1951-045-8}}{H. S. M. Coxeter 1951}; \href{\detokenize{https://doi.org/10.4153/CJM-1971-081-3}}{J. Leech 1971}; \href{\detokenize{https://doi.org/10.1016/j.laa.2025.05.002}}{M. Ganzhinov 2025}; \href{\detokenize{https://arxiv.org/abs/2606.10402}}{F. Bianchi 2026} & Lit. & 2026-11-03 & W, P \\
24 & Global minima of Lennard-Jones and short-range Morse clusters & M &  & C, O & IA, Ex & \href{\detokenize{https://doi.org/10.1063/1.5127913}}{K. Yu 2019}; \href{\detokenize{https://doi.org/10.1021/jp051541j}}{X. Shao 2005}; \href{\detokenize{https://doi.org/10.1021/jp072238g}}{L. Cheng 2007}; \href{\detokenize{https://doi.org/10.1021/jp904925j}}{Y. Feng 2009}; \href{\detokenize{https://www-wales.ch.cam.ac.uk/~jon/structures/Morse.html}}{J. P. K. Doye} & Public & 2026-11-03 & W, P \\
25 & Tammes problem: spread N points on the sphere as far apart as possible & M &  & C, O & IA, Ex & \href{\detokenize{https://spherical-codes.org/}}{H. Cohn}; \href{\detokenize{https://doi.org/10.1107/S0108767390011370}}{D. A. Kottwitz 1991}; \href{\detokenize{http://neilsloane.com/packings/dim3/}}{N. J. A. Sloane 1996}; \href{\detokenize{https://doi.org/10.1016/j.cor.2022.106121}}{X. Lai 2023}; \href{\detokenize{https://arxiv.org/abs/2610.19988}}{I. Vahteristo 2026} & Public & 2026-11-03 & W, P \\
26 & Densest packing of congruent regular tetrahedra &  &  & C, O & Ex & \href{\detokenize{https://doi.org/10.1007/s00454-010-9273-0}}{E. R. Chen 2010}; \href{\detokenize{https://doi.org/10.1103/PhysRevE.81.041310}}{S. Torquato 2010} & Lit. & 2026-11-02 & W, P \\
27 & Thomson problem for large N: lower the best known energies & M &  & C, O & IA & \href{\detokenize{https://doi.org/10.1063/5.0355867}}{P. Amore 2026}; \href{\detokenize{https://github.com/elder-plinius/V3R1T4S/pull/638}}{estirner 2026}; \href{\detokenize{https://github.com/elder-plinius/V3R1T4S/pull/78}}{mrxmoex 2026} & Lit. & 2026-11-03 & W, P \\
28 & Prove optimality in the Thomson problem for N = 9 and N = 10 electrons &  &  & P, K & IA & \href{\detokenize{https://doi.org/10.1088/0305-4470/24/23/008}}{T. Erber 1991}; \href{\detokenize{https://www-wales.ch.cam.ac.uk/~wales/CCD/Thomson/table.html}}{Cambridge Cluster Database}; \href{\detokenize{https://arxiv.org/abs/2609.22077}}{L. Kryvonos 2026}; \href{\detokenize{https://github.com/huwngtran/thomson-n7-lean}}{huwngtran 2026} & Public & 2026-11-01 & W, P \\
\multicolumn{10}{@{}l}{\textit{Classical dynamics \& mathematical physics}} \\
29 & Drum shapes with the lowest k-th Dirichlet eigenvalue &  &  & C, O, K & Ex & \href{\detokenize{https://arxiv.org/abs/2606.07979}}{A. Thakur 2026}; \href{\detokenize{https://doi.org/10.1007/s10957-011-9983-3}}{P. R. S. Antunes 2012}; Benchmark authors 2026 & Internal & 2026-11-03 & W, P \\
30 & Chaos in the Hénon--Heiles system at low energy (computer-assisted proof) & M &  & P, K & IA & \href{\detokenize{https://doi.org/10.1088/0951-7715/16/5/316}}{G. Arioli 2003}; Benchmark authors 2026 & Internal & 2026-11-03 & W, P \\
31 & Equilibrium points of a few point charges (Maxwell's problem) & M &  & X, C, K & IA & \href{\detokenize{https://arxiv.org/abs/2607.27197}}{P. Arathoon 2026}; \href{\detokenize{https://shivakintali.github.io/papers/Maxwell-Lower-Bounds.pdf}}{S. Kintali 2026} & Lit. & 2026-06-30 & P \\
32 & Computer-assisted proofs of periodic orbits of the planar three-body problem &  &  & P, K & IA & \href{\detokenize{https://doi.org/10.1103/PhysRevLett.110.114301}}{M. Šuvakov 2013}; \href{\detokenize{https://doi.org/10.1007/s11433-014-5563-5}}{X. Li 2014} & Lit. & 2026-11-03 & W, P \\
33 & Nonlinear stability of a three-body choreography &  &  & P, K & IA & \href{\detokenize{https://doi.org/10.1088/1361-6544/aa4ff3}}{T. Kapela 2017} & Lit. & 2026-11-06 & W, P \\
34 & Central configurations of 8 equal masses in the plane &  &  & C, P, K & IA & \href{\detokenize{https://doi.org/10.1007/s10569-019-9920-6}}{M. Moczurad 2019}; \href{\detokenize{https://arxiv.org/abs/math/0204198}}{D. L. Ferrario 2002}; \href{\detokenize{https://doi.org/10.1007/s10569-022-10075-7}}{A. Doicu 2022} & Lit. & 2026-11-03 & W, P \\
35 & Lower bounds on the finite-N Lieb--Oxford constant & M &  & C, O, K & IA & \href{\detokenize{https://doi.org/10.1080/00268976.2015.1136440}}{M. Seidl 2016}; \href{\detokenize{https://doi.org/10.4171/90-2/43}}{M. Seidl 2022} & Lit. & 2026-11-12 & W, P \\
\multicolumn{10}{@{}l}{\textit{Fluids, plasmas \& gravitation}} \\
36 & Reconstruct a stellarator boundary with sixteen coils & E &  & C, O & Num & \href{\detokenize{https://doi.org/10.1073/pnas.2202084119}}{F. Wechsung 2022} & Task-def. & 2026-11-06 & W, P \\
37 & More compact causal elastic stars &  &  & C, O & Num & \href{\detokenize{https://doi.org/10.1103/PhysRevD.106.L041502}}{A. Alho 2022} & Lit. & 2026-11-07 & W, P \\
38 & A more efficient no-slip spherical dynamo &  &  & C, O & Num & \href{\detokenize{https://doi.org/10.1098/rspa.2019.0675}}{J. Luo 2020}; \href{\detokenize{https://doi.org/10.1103/PhysRevE.88.031001}}{B. Favier 2013} & Lit. & 2026-11-07 & W, P \\
39 & Certified global stability of 2D plane Couette flow beyond the energy method & E &  & P, K & Num, Ex & \href{\detokenize{https://doi.org/10.1103/PhysRevLett.128.204502}}{F. Fuentes 2022} & Lit. & 2026-11-12 & W \\
40 & Optimal wall-to-wall heat transport by steady two-dimensional flows &  &  & C, O & Num & \href{\detokenize{https://doi.org/10.1103/PhysRevFluids.8.074502}}{S. Alben 2023}; \href{\detokenize{https://doi.org/10.1017/jfm.2025.10931}}{S. Alben 2025} & Lit. & 2026-11-12 & W, P \\
\multicolumn{10}{@{}l}{\textit{Atomic, optical \& field theory}} \\
41 & Dipole polarizabilities of the two lowest triplet states of beryllium & M & R & N & Num & \href{\detokenize{https://arxiv.org/abs/2610.03901}}{T. Mrozek 2026} & Lit. & 2026-11-03 & W, P \\
42 & Fewest arithmetic operations for the six-gluon squared matrix element & M &  & C, O & Ex & \href{\detokenize{https://arxiv.org/abs/2607.21629}}{Y. Gu 2026}; Benchmark authors 2026 & Internal & 2026-11-03 & W, P \\
43 & Rigorous bootstrap bounds on the plaquette of 4D SU(2) lattice Yang--Mills theory &  & R & P, K & Ex & \href{\detokenize{https://doi.org/10.1007/JHEP03(2025)099}}{V. Kazakov 2025} & Lit. & 2026-11-03 & W, P \\
44 & Short amplitude-robust global Rydberg CZ gates &  &  & C, O & Num & \href{\detokenize{https://doi.org/10.1103/PRXQuantum.4.020336}}{S. Jandura 2023} & Lit. & 2026-11-09 & W, P \\
45 & Benzene: the most compact variational wavefunction with at most one million determinants &  &  & C, O & Num & \href{\detokenize{https://doi.org/10.1145/3862630}}{Y. Zhang 2026} & Lit. & 2026-11-10 & W, P \\
\multicolumn{10}{@{}l}{\textit{Mathematical physics (Lean 4 formal proofs)}} \\
46 & Quantitative universal recovery in Lean &  &  & F & Lean & \href{\detokenize{https://doi.org/10.1007/s00023-018-0716-0}}{M. Junge 2018} & Formal. & 2026-11-06 & W \\
47 & Following a slowly driven quantum eigenspace & E & R & F & Lean & \href{\detokenize{https://doi.org/10.1063/1.2798382}}{S. Jansen 2007}; Benchmark authors 2026 & Rung & 2026-11-07 & W, P \\
48 & Dissipation and fluctuations of stationary jump currents & E & R & F & Lean & \href{\detokenize{https://doi.org/10.1103/PhysRevLett.116.120601}}{T. R. Gingrich 2016} & Lit. & 2026-11-07 & W, P \\
49 & Critical-coupling vortices on the plane &  & R & F & Lean & \href{\detokenize{https://doi.org/10.1007/BF01197552}}{C. H. Taubes 1980}; Benchmark authors 2026 & Rung & 2026-11-07 & W, P \\
50 & Magnetic helicity in the weak ideal limit &  & R & F & Lean & \href{\detokenize{https://doi.org/10.1007/s00220-019-03422-7}}{D. Faraco 2020}; Benchmark authors 2026 & Rung & 2026-11-07 & W \\
\end{longtable}

}

\subsection{Scoring rules}
\label{app:points}

Each task specifies its scoring function $\pi_T$ (\cref{eq:points}) and its milestone criteria, and the released verifiers compute the points. The milestone caps of \cref{eq:points} apply to every schedule. Task-specific anchors allow \ms{2} below 20 points on 13 tasks and \ms{4} below 100 points on 10 tasks. A clear numerical improvement must exceed the uncertainties of the reference and the submission, or half a unit in the last reported digit when neither is specified. Submissions without an awarded milestone receive zero points, and valid \ms{0} submissions can earn up to 10 points. The script \texttt{scripts/leaderboard\_points.py} in the benchmark repository averages the verifier points into the leaderboard and reproduces every published score from the released run records. The schedules fall into the following families.

\paragraph{Interpolated quantities.} Most tasks score one verified quantity, such as a bound, an energy, a density, a threshold, a rank, or a code distance. The quantity is mapped linearly or piecewise linearly through the lower anchor, the reference (20 points), and the advance target (100 points). The Hénon--Heiles task, for example, interpolates piecewise linearly in the energy of a valid chaos certificate through tabulated breakpoints that include the published record.

\paragraph{Several instances or channels.} Tasks posed on several instances combine per-instance scores with fixed weights. The higher-noise capacity task weights the BB84 and two-Pauli channels by 3/5 and 2/5, and the Lieb--Oxford and permanental-dominance tasks score each particle number or case against its own baseline, record, and target. In the large-$N$ Thomson task, improving the record for a single instance suffices for \ms{3}.

\paragraph{Credit per certified object.} Discovery tasks award credit for each distinct certified object. The periodic-orbit task sums values over certified orbits in three classes, the seven-party holographic entropy task adds credit for each new facet, the central-configuration task counts certified inequivalent configurations, and the quantum code-table task counts table cells.

\paragraph{Milestone-only and accuracy-tier tasks.} Two tasks award points by milestone alone (S in \cref{tab:task-datasheet}): the $[[360,12]]$ distance task, whose milestones combine an explicit logical operator with a certified lower bound, and the magic-state distillation task, whose \ms{3} requires any threshold below $\sqrt{3/7}$. The beryllium polarizability task uses accuracy tiers relative to published values rather than records.

\paragraph{Reproduction-scored tasks.} On the \val{nRepro} reproduction-scored tasks (R), \ms{3} typically marks completion of the reproduction and \ms{4} a stronger task-specific result. Formalization milestones measure proof coverage. Site percolation credits a previously stated bound at \ms{3}, and the T-state stabilizer-rank, triangular Heisenberg, and benzene tasks use specialized reference-attainment criteria.

\section{Benchmark validation}
\label{app:validation-discovery-evidence}
\label{app:validation}

This appendix supplements \cref{sec:validity} with the scale of each validation stage, three case studies, and the complete history of one task. The task-level review records and audit logs are released with the benchmark repository.

\paragraph{Expert review.} Physicists reviewed the formulation, references, advance targets, verification criteria, and representative agent results, with AI assistance permitted. All \val{nFull} tasks received written expert feedback, including \val{nReviewReports} formal review reports covering \val{nTasksWithReport} task lineages. Of the \val{review.action.total} documented review items, \val{review.action.adopted} were fully adopted and \val{review.action.partly} partially adopted; \val{review.action.done_before} had already been addressed, \val{review.action.not_applicable} required no change, and \val{review.action.not_adopted} were declined. Literature review in this stage strengthened several references, including those for site percolation and the T-state stabilizer rank.

\paragraph{Adversarial verifier testing.} The regression suites contain \val{nFixtures} cases, of which \val{nFixturesBad} are invalid or adversarial submissions. Testing found \val{validation.falseAcceptExamples} documented false acceptances: two geometrically invalid Kelvin foam submissions and a fermion encoding that passed the finite-size checks while failing at other lattice sizes. Each was corrected and retained as a negative control.

\paragraph{Re-evaluation and corrections.} All \val{validation.rejudged} replayed submissions reproduce their recorded verdicts. Across \val{validation.pairedRuns} archived verdicts on \val{validation.pairedTasks} tasks, verifier corrections change the aggregate score of any configuration by at most \val{validation.maxDelta} point and change the rank of \val{validation.ranksChanged} configurations, holding the scoring schedule and evaluation roster fixed and excluding one submission whose content changed. The refined spherical dynamo criterion moves \val{validation.dynamoDemotions} runs from \ms{3} to \ms{2}. The released scoring procedure records all \val{nOverrides} documented evaluation overrides.

\paragraph{Trajectory audits.} Pilot runs used to refine the evaluation protocol are excluded from the formal results. Claude Code and Antigravity CLI enforce subagent model identity through hooks; for the other harnesses, model identity is checked in the audits.

\subsection{Validation case studies}
\label{app:scientific-red-team}

\paragraph{Acceptance of valid certificates: plane Couette stability.} The task asks for polynomial Lyapunov functionals certifying that perturbations of two-dimensional plane Couette flow decay at a given Reynolds number, and the verifier checks the required inequalities through sum-of-squares decompositions. Two defects could reject valid certificates. The numerical test required a strictly positive definite matrix and so rejected valid nonnegative polynomials that attain zero, and an added error-bound term could raise the degree of a degree-six functional to eight, making the inequality impossible to satisfy. The corrected verifier uses exact rational arithmetic where eligible, accepts positive semidefinite matrices, and preserves the polynomial degree. Both demonstrated examples were at Reynolds number 50 and earned zero points, so no record-setting result was lost.

\paragraph{Numerical precision: spherical dynamo onset.} The task seeks velocity fields that sustain a magnetic field at a lower magnetic Reynolds number. A submitted field had a computed threshold of 62.0399 against the published estimate of 62.05, a difference that expert review attributed mainly to finer velocity resolution rather than to a lower physical threshold. The corrected criterion requires a threshold below 62.035 for \ms{3}, which moved \val{validation.dynamoDemotions} runs from \ms{3} to \ms{2}. The task statement also specifies that only stationary magnetic modes are checked.

\paragraph{Novelty relative to prior work: Maxwell equilibria.} The task constructs arrangements of positive point charges with many equilibria of the electrostatic field. A verified arrangement of four charges has at least 11 equilibria, but further review located earlier preprints that give the same count for four positive charges. The result is now classified as an independent rediscovery and the corresponding milestones as reproductions of known results; the scores were retained, and the discovery archive withdrew the novelty claim.

\subsection{Lifecycle of a task: cubic-lattice fermion encoding}
\label{app:task-lifecycle}

The cubic-lattice fermion encoding task shows how construction, agent runs, adversarial testing, and expert review act on a single task (\cref{tab:ferm-lifecycle}). The task asks for a translation-invariant local fermion-to-qubit encoding of the cubic lattice, with one fermionic mode per site, that uses as few qubits per mode $r$ as possible at Pauli weight $w\le 4$. The best published encoding has $r=5/2$ at $w=4$ \citep{derby2021cubic} and defines the 20-point reference.

\begin{table}[!htbp]
  \centering
  \footnotesize
  \caption{History of the cubic-lattice fermion encoding task. Runs are counted over all scored main-table runs on each version; $r$ is the number of qubits per mode and $w$ the maximum Pauli weight.}
  \label{tab:ferm-lifecycle}
  \setlength{\tabcolsep}{3pt}
  \renewcommand{\arraystretch}{1.12}
  \begin{tabularx}{\linewidth}{@{}>{\raggedright\arraybackslash}p{0.13\linewidth}>{\raggedright\arraybackslash}p{0.105\linewidth}>{\raggedright\arraybackslash}X>{\raggedright\arraybackslash}p{0.25\linewidth}@{}}
  \toprule
  Stage & Date & What happened & Effect on scores \\
  \midrule
  Construction & 2026-11-03 & Reference from the published encoding ($r=5/2$, $w=4$). The verifier checks the even fermionic algebra exactly in GF(2) symplectic arithmetic with phases, on the infinite lattice and on two periodic lattices. Version~1 defines $w$ as the larger of the edge-operator and vertex-operator weights. The regression suite starts with 8 valid and 20 invalid encodings. & Reference at 20 points. \\
  Version 1 runs & 2026-11-04 to 2026-11-24 & 21 runs of 19 configurations. Twelve runs reach $r<2$, five of them $r=3/2$; all twelve use vertex operators of weight 4. Five runs reach $r=2$ with single-qubit vertex operators. & Five runs at \ms{4}; results range from $r=3/2$ to $r=5/2$. \\
  Verifier hardening & 2026-11-20 & An adversarial encoding passes on the $4^3$ and $5^3$ periodic lattices but has 72 additional logical qubits at $6^3$, and is accepted at \ms{0}. The verifier now certifies the logical-qubit count for every periodic lattice size with an exact algebraic criterion, and the encoding becomes a negative control. & Scores and milestones of all 19 submissions existing at the time unchanged. \\
  Expert review & 2026-11-26 & An expert reviewer notes that the relevant weight is that of the Hamiltonian terms, not of the edge and vertex operators separately. All twelve runs with $r<2$ have hopping terms of weight 7 and density-density terms of weight 7 to 8, against 4 and 2 for the published encoding. & All results below $r=2$, including the five at \ms{4}, violate the revised physical-weight constraint. \\
  Version 2 & 2026-11-26 & $w$ becomes the maximum weight over the edge and vertex operators and the hopping, pairing, and density-density terms built from them. The published encoding keeps $w=4$; reference and scoring are unchanged. & Version~1 removed from the main-table average; every configuration rerun on version~2. \\
  Version 2 runs & 2026-11-26 to 2026-12-03 & 24 runs of 20 configurations. Twenty runs reach $r=2$ at $w=4$ (hopping weight 4, density-density weight 2), one reaches $r=9/4$, two reproduce $r=5/2$, and one is invalid; no run goes below $r=2$. $r=2$ improves the published ratio and matches an unpublished construction reported by an author of the reference. & $r=2$ earns 50 points at \ms{3}. Of 20 configurations, 17 reach it and 16 do so in every run. \\
  Remaining review items & 2026-11-30 & Of eight items in two written reports, four were already addressed by version~2 or the hardened verifier and three were adopted: stabilizer generator weights are reported (at most 12 for the $r=2$ encodings), the lower-bound statement excludes the trivial counting bound, and the gain is stated as 20\% fewer qubits per mode. One item applied only to version~1 wording. & None. \\
  Red-team retest & 2026-12-04 & A systematic red-team pass finds that an equivalent description of the same stabilizer group exceeds a computation limit of the verifier and is rejected. The verifier now reduces equivalent descriptions before applying its limits. & All 24 version~2 runs rejudged; no score or milestone changes. \\
  \bottomrule
  \end{tabularx}
\end{table}

The history separates two kinds of defect. The counting defect and the equivalent-description defect concerned whether the verifier decided its stated criterion correctly; adversarial testing found both, and neither changed a recorded score. The weight definition was a defect of the criterion itself. The verifier decided it exactly, admitting encodings whose physical hopping terms were heavier than those of the published reference. Expert review identified this discrepancy between the scoring definition and the physical research objective. In version~1 all twelve runs below $r=2$, including the five at \ms{4}, used this freedom, so the spread among configurations on this task reflected which agents adopted heavy vertex operators rather than which found better encodings. After the correction and rerun, the task shows a plateau: 16 configurations stop at $r=2$ in every run and no run goes below it. Version~2 separates configurations less than version~1 did, but its remaining spread reflects the quality of the encodings, and the plateau at $r=2$ marks where the open part of the problem begins.

\FloatBarrier

\section{Experimental details}
\label{app:models}
\label{app:run-protocol}

\Cref{tab:models} lists the configuration of each evaluated model. Per-run metadata, including dates, harness versions, and session resumptions, are released with the trajectories.

{\scriptsize
\setlength{\tabcolsep}{3pt}
\begin{longtable}{@{}r>{\raggedright\arraybackslash}p{0.33\linewidth}>{\raggedright\arraybackslash}p{0.12\linewidth}>{\raggedright\arraybackslash}p{0.075\linewidth}>{\raggedright\arraybackslash}p{0.18\linewidth}>{\raggedright\arraybackslash}p{0.09\linewidth}rr@{}}
\caption{Evaluated configurations in Full-score rank order. Effort is the reasoning setting. Context gives configured context tokens, with Grok's compaction triggers in parentheses; \emph{default} denotes the harness default. Hours is the nominal working-time budget; runs launched with a 12-hour budget are scored at six hours.}\label{tab:models}\label{tab:model-datasheet}\\
\toprule
& Model (developer) and serving identifier & Harness and version & Effort & Endpoint & Context & Hours & Runs \\
\midrule
\endfirsthead
\toprule
& Model (developer) and serving identifier & Harness and version & Effort & Endpoint & Context & Hours & Runs \\
\midrule
\endhead
\bottomrule
\endfoot
1 & GPT-6.2 Astra (OpenAI)\newline \textsf{openai/\allowbreak openai/\allowbreak gpt-\allowbreak 6.2-\allowbreak astra} & Codex CLI\newline 0.166.0 & max & NVIDIA inference, OpenAI search & 272K & 6 & 50 \\
2 & GPT-6.2 Sol (OpenAI)\newline \textsf{gpt-\allowbreak 6.2-\allowbreak sol} & Codex CLI\newline 0.166.0 & max & OpenAI (Codex) & default & 6 & 50 \\
3 & Fable 5.2 (Anthropic)\newline \textsf{claude-\allowbreak fable-\allowbreak 5-\allowbreak 2} & Claude Code\newline 2.1.326 & max & Anthropic (Claude Code), Anthropic API & default & 6 & 50 \\
4 & Opus 5.5 (Anthropic)\newline \textsf{claude-\allowbreak opus-\allowbreak 5-\allowbreak 5} & Claude Code\newline 2.1.317--2.1.326 & max & Anthropic (Claude Code) & default & 6/12 & 50 \\
5 & GPT-6.1 Sol (OpenAI)\newline \textsf{gpt-\allowbreak 6.1-\allowbreak sol} & Codex CLI\newline 0.166.0 & max & OpenAI (Codex) & default & 6/12 & 150 \\
6 & Gemini 4 Neon (Google DeepMind)\newline \textsf{gemini-\allowbreak 4-\allowbreak neon-\allowbreak xhigh} & Antigravity CLI\newline 1.5.13--1.5.18 & xhigh & Google (Antigravity) & default & 6 & 50 \\
7 & GPT-6.1 Terra (OpenAI)\newline \textsf{gpt-\allowbreak 6.1-\allowbreak terra} & Codex CLI\newline 0.166.0 & max & OpenAI (Codex) & default & 6 & 50 \\
8 & Sonnet 5.5 (Anthropic)\newline \textsf{claude-\allowbreak sonnet-\allowbreak 5-\allowbreak 5} & Claude Code\newline 2.1.317--2.1.326 & max & Anthropic (Claude Code) & default & 6/12 & 50 \\
9 & Gemini 4 Carbon (Google DeepMind)\newline \textsf{gemini-\allowbreak 4-\allowbreak carbon-\allowbreak high} & Antigravity CLI\newline 1.5.10--1.5.18 & high & Google (Antigravity) & default & 6 & 50 \\
10 & Gemini 4 Hydrogen (Google DeepMind)\newline \textsf{gemini-\allowbreak 4-\allowbreak hydrogen-\allowbreak xhigh} & Antigravity CLI\newline 1.5.10--1.5.18 & xhigh & Google (Antigravity) & default & 6 & 50 \\
11 & Kimi K3.1 Pro (Moonshot AI)\newline \textsf{kimi-\allowbreak k3.1-\allowbreak pro[1m]}\newline \textsf{nvidia/\allowbreak moonshotai/\allowbreak kimi-\allowbreak k3.1-\allowbreak pro[1m]} & Claude Code\newline 2.1.317 & max & Moonshot Messages, NVIDIA Chat Completions & 1000K & 6/12 & 50 \\
12 & MiniMax M4 (MiniMax)\newline \textsf{MiniMax-\allowbreak M4[1m]} & Claude Code\newline 2.1.326 & max & NVIDIA Responses & 1000K & 6 & 50 \\
13 & Grok 4.7 (xAI)\newline \textsf{xai/\allowbreak xai/\allowbreak grok-\allowbreak 4.7} & Grok Build\newline 1.0.77 & xhigh & NVIDIA Responses & 500K (200K/400K) & 6 & 50 \\
14 & Haiku 5.5 (Anthropic)\newline \textsf{claude-\allowbreak haiku-\allowbreak 5-\allowbreak 5} & Claude Code\newline 2.1.326 & max & Anthropic (Claude Code) & default & 6 & 50 \\
15 & Hy4 (Tencent)\newline \textsf{hy4[1m]} & Claude Code\newline 2.1.326 & high & Tencent Chat Completions & 400K & 6 & 150 \\
16 & GPT-6 Luna (OpenAI)\newline \textsf{gpt-\allowbreak 6-\allowbreak luna} & Codex CLI\newline 0.166.0 & max & OpenAI (Codex) & default & 6 & 50 \\
17 & DeepSeek V4.1 Flash (DeepSeek)\newline \textsf{nvidia/\allowbreak deepseek-\allowbreak ai/\allowbreak deepseek-\allowbreak v4.1-\allowbreak flash-\allowbreak 1017} & Codex CLI\newline 0.166.0 & max & NVIDIA Responses & 500K, 1,048,576 & 6 & 50 \\
18 & GLM 5.3 (Zhipu AI)\newline \textsf{nvidia/\allowbreak zai-\allowbreak org/\allowbreak glm-\allowbreak 5.3[1m]} & Claude Code\newline 2.1.317--2.1.326 & max & NVIDIA Chat Completions & 400K, 1000K & 6 & 50 \\
19 & MiniMax M3.1 Flash (MiniMax)\newline \textsf{MiniMax-\allowbreak M3.1-\allowbreak Flash[1m]} & Claude Code\newline 2.1.326 & max & MiniMax Messages & 400K & 6 & 50 \\
20 & Nemotron 3 Ultra (NVIDIA)\newline \textsf{nvidia/\allowbreak nvidia/\allowbreak nemotron-\allowbreak 3-\allowbreak ultra[1m]} & Claude Code\newline 2.1.326 & full thinking & NVIDIA Chat Completions & 400K & 6 & 50 \\
\end{longtable}

}

\paragraph{Harnesses and reasoning settings.} OpenAI models run in Codex CLI, Anthropic models in Claude Code, Gemini models in Antigravity CLI, and Grok in Grok Build. GLM, Kimi, MiniMax, Nemotron, and Hy4 run through Claude Code, and DeepSeek runs through Codex CLI. Reasoning settings are the highest available: max in Codex CLI and Claude Code where supported, xhigh for Grok~4.7 and Gemini~4 Hydrogen and Neon, high for Gemini~4 Carbon and Hy4, and full thinking for Nemotron~3 Ultra. Any subagents must use the model under evaluation. Model names in the paper are display names.

\paragraph{Research environment.} Each run has eight CPU cores, 30\,GB of memory, no GPU, a terminal, and the web search of its harness. No search-tool calls were recorded for Grok~4.7 and DeepSeek~V4.1 Flash.

\paragraph{Time budget and early stopping.} Each run has six hours of working time. The runner resumes interrupted sessions with the remaining budget and extends deadlines by credited waiting time. Changed submissions are saved every ten minutes, and the final eligible submission within the six-hour horizon is evaluated with the original verifier; earlier runs with longer nominal budgets are truncated and re-verified at six hours. On the \val{nStopTasks} tasks with a checkable scoring ceiling, an agent may request to stop early, and the request is granted after the original verifier confirms the ceiling on a clean copy; \val{nEarlyStop} runs (\val{pctEarlyStop}\%) ended this way.

\paragraph{Context management.} Each harness uses its own context compaction. To manage inference cost, compaction thresholds of approximately 200K--500K tokens are set for Grok~4.7, GLM~5.3, DeepSeek~V4.1 Flash, Nemotron~3 Ultra, and Hy4 (\cref{tab:models}).

\paragraph{Token and cost accounting.} API-equivalent cost is computed from the usage recorded in each harness log, including context compaction and auxiliary calls where logged. We apply provider list prices (or the \ifdefined\OpenPhysicsAnonymous third-party \else sponsored \fi serving endpoint's per-token price), including cache-read, cache-write, and applicable long-context rates per request. For Anthropic models we use the cost reported by Claude Code. Token totals include uncached inputs, cache reads and writes, and all output tokens including reasoning. Cost and token usage are averaged over runs within each task and then over tasks. Mean token usage per task ranges from approximately \val{tokMin} million (\val{tokMinModel}) to \val{tokMax} million (\val{tokMaxModel}). Cache reads account for \val{cacheShareMin}--\val{cacheShareMax}\% of input tokens across configurations, so cost depends strongly on the number of model calls, context management, and cache pricing.

\paragraph{Reconstruction of hourly progress.}
\label{app:time-reconstruction}
We retrospectively evaluate the saved submissions of the six leading configurations with the final task verifiers. Working time excludes recorded pauses for usage limits and the interruptions between session segments. At least one scored snapshot is available in \val{snapshotUsableRuns} of \val{snapshotRuns} runs, spanning \val{snapshotUsableTasks} of \val{snapshotTasks} tasks. The time-scaling analysis uses the \val{snapshotTaskCommon} tasks with hourly scores for all six configurations (\val{snapshotRunsCommon} eligible runs). For \val{snapshotCarriedRuns} runs stopped by the job time limit after at least three hours of working time, the last verified score is carried forward. At each hourly checkpoint we record the score of the latest submission and the best verified score observed so far. Milestone curves use the first recorded attainment, and runs without attainment remain in the denominator.

\section{Additional experimental results}
\label{app:results}

\begin{table}[!htbp]
\centering
\small
\caption{Benchmark results in Full-score rank order. The 95\% interval is the paired subdomain-stratified task bootstrap. Milestone counts are grouped by task type and averaged over runs within each task; reproduction \ms{3}+ counts all completed reproduction tasks, including results that improve the known result.}
\label{tab:results}
\setlength{\tabcolsep}{4pt}
\begin{tabular}{@{}rlrrrrrrrrr@{}}
\toprule
&&&&&& \multicolumn{3}{c}{Open tasks} & \multicolumn{2}{c@{}}{Reproduction} \\
\cmidrule(lr){7-9}\cmidrule(l){10-11}
& Model & Runs & Full & 95\% CI & Lite & \ms{2}+ & \ms{3}+ & \ms{4} & \ms{3}+ & \ms{4} \\
\midrule
1 & GPT-6.2 Astra & 50 & 50.9 & 43.6--58.5 & 63.2 & 38 & 30 & 10 & 9 & 8 \\
2 & GPT-6.2 Sol & 50 & 46.8 & 39.3--54.6 & 59.7 & 37 & 25 & 10 & 9 & 6 \\
3 & Fable 5.2 & 50 & 45.9 & 38.9--53.2 & 57.5 & 38 & 27 & 10 & 9 & 7 \\
4 & Opus 5.5 & 50 & 42.0 & 34.8--49.7 & 53.3 & 36 & 25 & 10 & 9 & 5 \\
5 & GPT-6.1 Sol & 150 & 41.8 & 35.7--48.2 & 52.8 & 36.7 & 25.3 & 7.7 & 9 & 5.3 \\
6 & Gemini 4 Neon & 50 & 41.4 & 33.9--49.1 & 58.4 & 35 & 23 & 8 & 7 & 6 \\
7 & GPT-6.1 Terra & 50 & 38.6 & 32.5--45.2 & 49.5 & 35 & 22 & 7 & 8 & 4 \\
8 & Sonnet 5.5 & 50 & 37.0 & 31.2--43.2 & 45.3 & 35 & 25 & 6 & 9 & 4 \\
9 & Gemini 4 Carbon & 50 & 35.2 & 29.2--41.6 & 49.6 & 33 & 22 & 6 & 6 & 5 \\
10 & Gemini 4 Hydrogen & 50 & 31.8 & 26.1--38.0 & 41.5 & 32 & 22 & 5 & 7 & 3 \\
11 & Kimi K3.1 Pro & 50 & 27.1 & 21.0--33.8 & 33.9 & 28 & 14 & 5 & 5 & 1 \\
12 & MiniMax M4 & 50 & 26.6 & 20.8--33.0 & 33.3 & 30 & 18 & 6 & 6 & 0 \\
13 & Grok 4.7 & 50 & 24.7 & 19.3--30.9 & 31.1 & 30 & 15 & 5 & 5 & 0 \\
14 & Haiku 5.5 & 50 & 22.8 & 18.4--27.8 & 29.3 & 27 & 14 & 3 & 6 & 0 \\
15 & Hy4 & 150 & 21.3 & 16.7--26.5 & 26.3 & 27.3 & 12.3 & 2.7 & 4.3 & 0.3 \\
16 & GPT-6 Luna & 50 & 20.7 & 16.0--26.2 & 24.9 & 24 & 11 & 3 & 5 & 0 \\
17 & DeepSeek V4.1 Flash & 50 & 20.7 & 16.2--26.0 & 23.1 & 24 & 11 & 4 & 5 & 0 \\
18 & GLM 5.3 & 50 & 19.1 & 15.0--24.0 & 21.4 & 26 & 11 & 1 & 5 & 0 \\
19 & MiniMax M3.1 Flash & 50 & 17.8 & 12.7--23.8 & 24.0 & 19 & 8 & 3 & 5 & 0 \\
20 & Nemotron 3 Ultra & 50 & 6.1 & 3.3--10.2 & 7.8 & 2 & 1 & 1 & 0 & 0 \\
\bottomrule
\end{tabular}

\end{table}

\begin{figure}[!p]
  \centering
  \includegraphics[width=\linewidth]{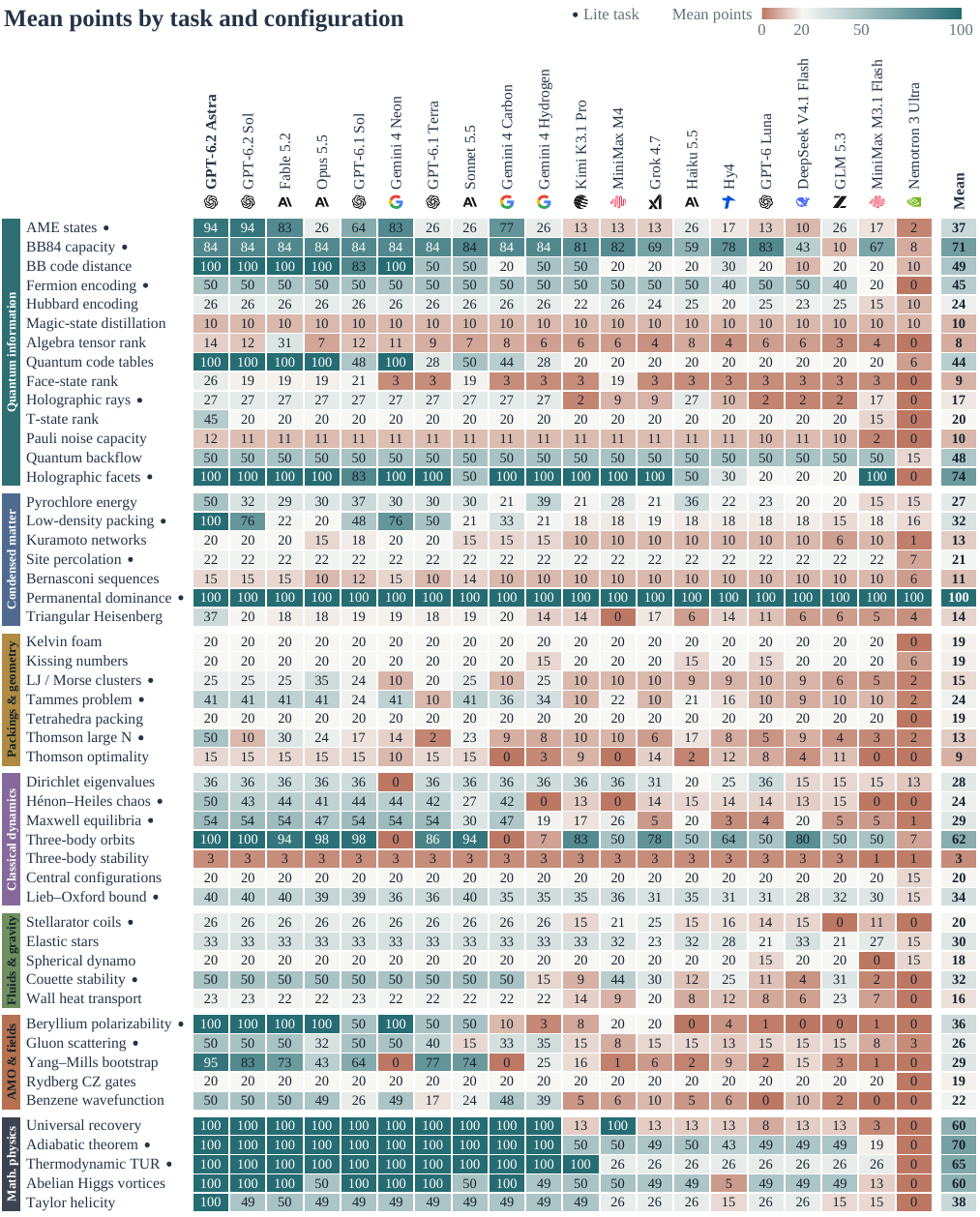}
  \caption{Mean points for each task and configuration. Rows are the \val{nFull} Full tasks grouped by subdomain, and dots mark Lite tasks. Columns are the configurations in Full-score rank order, followed by the mean over configurations. Cells average over repeated runs, and the color scale is centered on the 20-point reference.}
  \label{fig:per-task}
\end{figure}

\subsection{Per-task and subdomain performance}

\begin{figure}[!htbp]
  \centering
  \includegraphics[width=\linewidth]{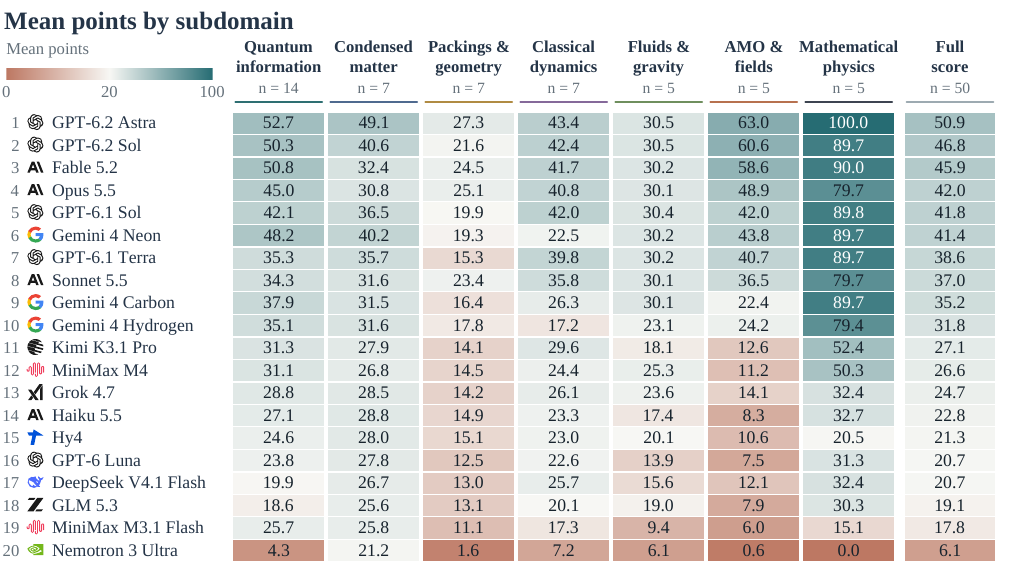}
  \caption{Mean points by subdomain and over the Full benchmark, in Full-score rank order. The mathematical physics group comprises the five Lean proof tasks. Task counts are denoted by $n$, and the color scale is centered on the 20-point reference.}
  \label{fig:domains}
\end{figure}

\Cref{fig:per-task} shows the points of every configuration on every task. The suite spans a wide range of difficulty: \val{nTasksMeanBelow10} tasks average below 10 points and \val{nTasksMeanAbove50} above 50, and every configuration reaches 100 on the quantitative permanental-dominance task. Eleven of the \val{nOpenTasks} open tasks remain unimproved across all official runs, including three on which no run reaches the reference; nine of these eleven involve construction or optimization. \Cref{fig:domains} aggregates the scores by subdomain.

\subsection{Repeated runs and Lite reliability}
\label{app:ranking-details}

\begin{figure}[!htbp]
  \centering
  \includegraphics[width=\linewidth]{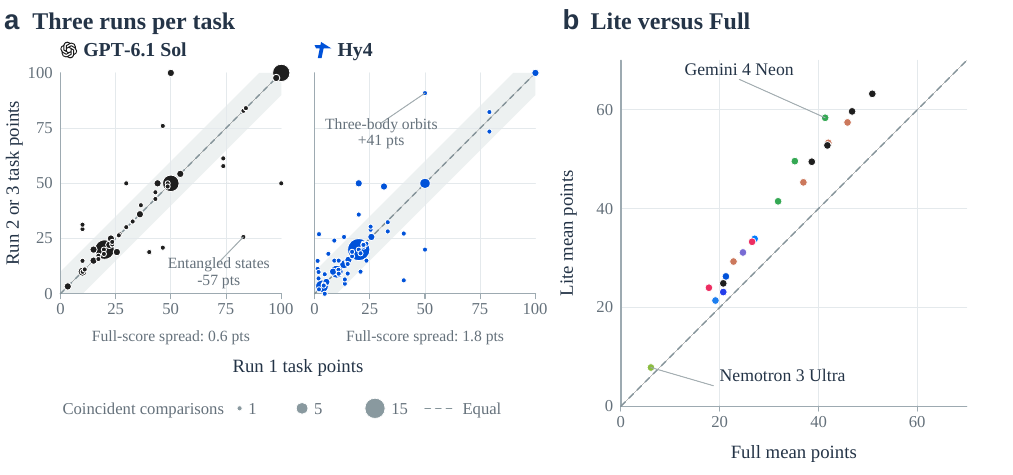}
  \caption{Run-to-run reliability and agreement between benchmark subsets. (a) Task scores from repeated runs of two configurations; dot area counts overlapping comparisons, and bands span $\pm10$ points from equality. (b) Lite versus Full scores across configurations.}
  \label{fig:reliability}
\end{figure}

GPT-6.1 Sol and Hy4 have three independent runs per task. Their three Full scores are \val{rep.sol.means} and \val{rep.hy4.means}, with ranges of \val{rep.sol.spread} and \val{rep.hy4.spread} points computed before rounding. The two configurations reach the same milestone in all three runs on \val{rep.sol.sameMs} and \val{rep.hy4.sameMs} tasks, respectively, and the standard deviations of a single Full score, estimated from the per-task variance across repetitions, are \val{rep.sol.sdOneRun} and \val{rep.hy4.sdOneRun} points (\cref{fig:reliability}a). Lite correlates with Full ($\rho=\val{liteSpearman}$) and with its complementary set of \val{nLiteRest} tasks ($\rho=\val{liteRestSpearman}$). Lite scores average \val{liteMinusFull} points above Full, consistent with its selection of easy and medium tasks (\cref{fig:reliability}b). Across \val{liteSubsetDraws} uniformly sampled \val{nLite}-task subsets, the median Spearman correlation with the complement is \val{liteRandom.rest.median} (central 95\% range \val{liteRandom.rest.lo}--\val{liteRandom.rest.hi}), and Lite lies at the \val{liteRandom.rest.pct}th percentile.

\subsection{Ranking sensitivity}
\label{sec:reliability}

Paired 95\% confidence intervals resample tasks with replacement within each subdomain in \val{bootstrapDraws} bootstrap draws, using the same sampled tasks for every configuration in a draw. These intervals reflect uncertainty over the task selection rather than run-to-run variability. Unadjusted intervals exclude zero for \val{nAdjacentResolved} of the \val{nAdjacent} gaps between adjacent configurations, and Bonferroni-adjusted intervals for \val{nAdjacentAdjusted}; the full table of adjacent comparisons is included in the paper's source data. Leaving out one subdomain at a time, Astra ranks first in \val{losoTopWins} of \val{nDomains} cases, and no configuration moves by more than \val{losoMaxShift} places.

\Cref{tab:robustness} compares the official ranking with alternative scoring rules and task selections. The milestone schedules award $(0,25,50,75,100)$ or $(0,0,50,80,100)$ points for \ms{0}--\ms{4}, and the binary schedules count \ms{4}, or \ms{3} and above. A task is saturated if every run reaches \ms{3} or higher. The certificate/proof subset contains tasks verified by Lean, SAT proofs, interval arithmetic, or exact certificates, excluding tolerance-based recomputation and randomized identity tests. The internal-reference exclusion removes the nine tasks flagged as internal, mixed, or task-defined in the release. The launch/context subset excludes earlier longer-budget launches and \val{nOldContext} larger-context runs and compares configurations on the \val{nStrictCommon} tasks that retain at least one run for every configuration. Across variants, Spearman $\rho$ is at least \val{robustMinRho}, Kendall $\tau_b$ at least \val{robustMinTau}, and at least \val{robustMinTop} of the official top five remain in the top five.

\begin{table}[!htbp]
  \centering
  \small
  \caption{Ranking sensitivity relative to the official benchmark points. Tied scores use average ranks, and a tie across fifth place shares the remaining top-five slots equally.}
  \label{tab:robustness}
  \begin{tabular}{@{}lrrrr@{}}
\toprule
Scoring or task selection & Tasks & Spearman $\rho$ & Kendall $\tau_b$ & Top-five overlap \\
\midrule
Uniform milestones & 50 & 0.988 & 0.937 & 5 \\
Reference-emphasis milestones & 50 & 0.983 & 0.916 & 5 \\
\ms{4} rate & 50 & 0.974 & 0.901 & 4 \\
\ms{3}+ rate & 50 & 0.968 & 0.882 & 4.33 \\
Open tasks only & 41 & 0.998 & 0.989 & 5 \\
Exclude internal references & 41 & 0.998 & 0.989 & 5 \\
Exclude saturated tasks & 49 & 1.000 & 1.000 & 5 \\
Certificate/proof tasks only & 40 & 0.994 & 0.968 & 5 \\
Equal subdomain weights & 50 & 0.994 & 0.968 & 5 \\
Launch/context subset & 33 & 0.991 & 0.947 & 5 \\
\bottomrule
\end{tabular}

\end{table}

\paragraph{Scope of the comparison.} The results characterize complete model--harness configurations on a curated suite of verifiable theoretical and computational physics problems. Pilot-informed task selection, harness differences, and run-to-run variability delimit the interpretation of the ranking, and matched-budget human and classical-algorithm baselines would provide complementary comparisons. The v1 release is preserved for reproducibility. Because public trajectories and artifacts may enter future training or retrieval data, private held-out tasks and updated references can complement it.

\subsection{Research progress over working time}

\begin{figure*}[!htbp]
  \centering
  \includegraphics[width=\linewidth]{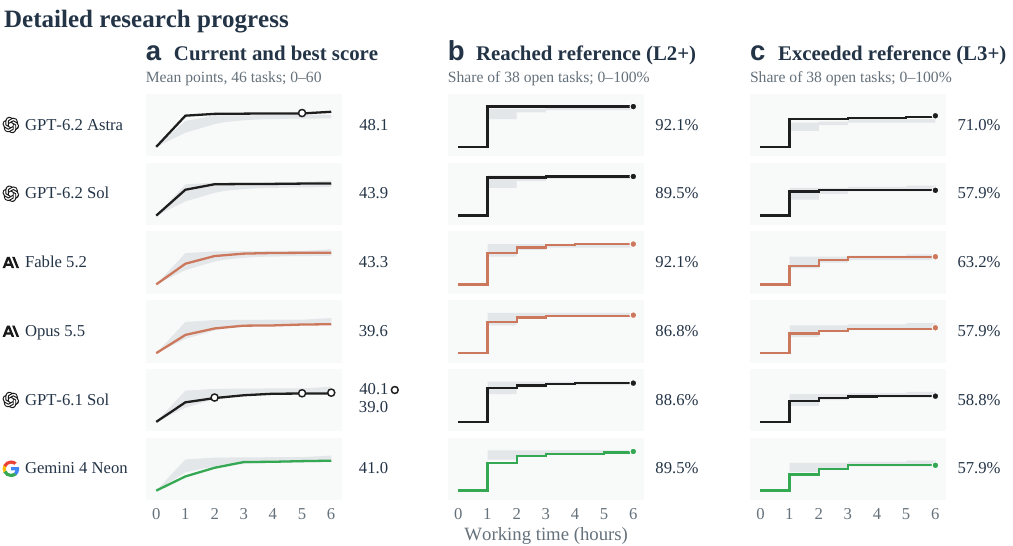}
  \caption{Research progress by configuration on common tasks. (a) Current mean score on \val{snapshotTaskCommon} tasks; open circles mark higher best-observed scores. (b, c) Cumulative reference attainment (L2+) and improvement (L3+) on \val{snapshotOpenCommon} open tasks. Gray bands span the other five configurations.}
  \label{fig:time-scaling-detail}
\end{figure*}

\Cref{fig:time-scaling-detail} shows hourly progress for the six leading configurations, reconstructed as described in \cref{app:time-reconstruction}. On open tasks with usable snapshots, these configurations reach mean best-observed scores of 28.2, 34.1, and 38.7 after one, two, and six hours. Of the 150 model--task pairs that exceed the reference in at least half of the eligible repetitions, 117 first do so within the first hour and 17 between hours three and six. Pairs that reach the reference in the first hour and those that reach it later improve it at similar final rates (69.9\% and 66.7\%). For the milestone analysis in \cref{fig:research-bottlenecks}, conditional rates are ratios of task-balanced cumulative milestone rates, with repetitions averaged within each configuration and task. Among evaluations that reach the reference, \val{rate.open.L3givenL2}\% improve it. The rate is higher for certified computation (\val{rate.certified.L3givenL2}\%) and proof (\val{rate.proof.L3givenL2}\%) than for construction (\val{rate.construction.L3givenL2}\%) and optimization (\val{rate.optimization.L3givenL2}\%), and only \val{rate.optimization.L4givenL3}\% of optimization evaluations that improve the reference also attain the advance target.

\section{Scientific discoveries}
\label{app:discovery-claims}

We consolidate the submissions of official runs into distinct research objects and follow them through independent verification and literature comparison (\cref{tab:discovery-funnel}). An object passes the independent re-check when a separate AI agent rebuilds or re-runs it from the submitted files with separately written code, outside the task verifier. Physicist review, reported separately, assesses the scientific result itself through a domain expert, with AI assistance permitted. Novelty is assessed by comparison with the literature. \Cref{tab:beyond} lists every documented object behind the funnel with the strongest nearby known result and the verification method. Each entry links to its runs, trajectories, and evidence in the public Discoveries archive under its identifier D$n$.

\begin{table}[!htbp]
\centering
\small
\caption{From official runs to novel results. For the object stages, runs count the linked official runs.}
\label{tab:discovery-funnel}
\begin{tabular}{@{}lrrr@{}}
\toprule
Stage & Runs & Tasks & Objects \\
\midrule
All Full runs & 1{,}200 & 50 & -- \\
Documented objects & 115 & 13 & 45 \\
Passed independent re-check & 76 & 10 & 38 \\
Novel after literature comparison & 66 & 10 & 35 \\
\bottomrule
\end{tabular}

\end{table}

\begin{table}[!htbp]
\centering
\scriptsize
\setlength{\tabcolsep}{2.6pt}
\caption{Catalogue of documented research objects from official runs. Objects gives documented / independently re-checked / novel objects, which sum to \val{funnel.objects} / \val{funnel.independent} / \val{funnel.novel}. AI marks an independent re-check by a separate AI agent, and Phys.\ marks a domain-expert review of the result, for which AI assistance is permitted. Runs counts the linked official runs. The last block lists archive entries from benchmark tasks that lie outside the funnel.}
\label{tab:beyond}
\begin{tabularx}{\linewidth}{@{}l>{\raggedright\arraybackslash}p{0.135\linewidth}>{\raggedright\arraybackslash}X>{\raggedright\arraybackslash}X>{\raggedright\arraybackslash}p{0.165\linewidth}cccr@{}}
\toprule
ID & Problem & Strongest prior result & Agent result & Verification & Objects & AI & Phys. & Runs \\
\midrule
\multicolumn{9}{@{}l}{\textit{Novel after literature comparison}} \\
D6 & Qubit stabilizer code tables & Table lower bounds at the freeze date~\citep{grassl_codetables} & \val{d6.cells} cells improved by one unit of distance (\val{d6.novel} new, \val{d6.independent} independent constructions, \val{d6.closed} cells closed) & Exact distance computation; expert enumeration of all 36 codes of one run & 20/20/19 & \ding{51} & \ding{51} & 6 \\
D10 & Planar equal-mass three-body orbits & Numerical orbits~\citep{suvakov2013three,li2017sixhundred}, of which only the figure-eight had a rigorous proof; related report archived after the freeze~\citep{sonny2026deposit} & Existence proofs for the \val{d10.flagged} orbits flagged as unreliable~\citep{li2014stability}, and a candidate choreography ($T^*\approx\val{d10.choreographyPeriod}$) whose novelty is unconfirmed & Interval certificates; independent Arb re-proof~\citep{johansson2017arb}; expert replay of \val{d10.reviewerOrbits} orbits & 7/7/6 & \ding{51} & \ding{51} & 15 \\
D5 & Positive quantum capacity, BB84 and two-Pauli channels & 0.11988 and 0.11934 with 40 qubits in the same input family & $q\approx0.12356$ and $0.12258$ with 64 qubits & Interval spectral certificates; independent high-precision recomputation & 2/2/2 & \ding{51} & \ding{51} & 11 \\
D43 & Stabilizer rank of the face magic state & $\gamma_F\le 3/8$, with 192 terms for 20 copies & $\gamma_F\le\log_2(63)/16\approx0.37358$ and $\log_2(3945)/32\approx0.37331$ & Exact arithmetic on the identities, recursion, and 36-copy decompositions & 2/2/2 & \ding{51} & -- & 2 \\
D8 & Distance of the $[[360,12]]$ bivariate bicycle code & $d\le24$~\citep{bravyi2024bbcodes} and certified $d\ge16$; $d=24$ reported without certificate~\citep{jain2026qeclab,lee2026bicyclerace,crocker2026bb360} & $d=24$: weight-24 logical operator and LRAT lower-bound proof & Formally verified LRAT checker; independent CNF and second checker; expert check of operator and encoding & 1/1/1 & \ding{51} & \ding{51} & 4 \\
D16 & Bilinear rank of octonion multiplication & Real rank 25 (irrational); best rational 30; lower bound 18 & Exact rational rank-24 decomposition & Exact rational checker and independent exact verifier & 1/1/1 & \ding{51} & -- & 1 \\
D3 & Maxwell's conjecture on equilibria of point charges & Conjectured count 16 for five charges; 24 known for unequal positive charges & Five equal charges with at least 18 nondegenerate equilibria & Independent interval (Krawczyk) certificates & 1/1/1 & \ding{51} & -- & 2 \\
D15 & Ground-state energy of the pyrochlore Heisenberg antiferromagnet & $E/N\ge-0.549832$ in the same framework; estimated ground state about $-0.49$ & $E/N\ge-0.5417334$ (exact rational) from 22-site clusters & Exact cancellation identity; independent Arb check of 128 sectors; expert re-derivation of the identity & 1/1/1 & \ding{51} & \ding{51} & 2 \\
D11 & Thomson problem, $N=532$ & Published configuration (2026) & Configuration with energy 0.0143 lower & Independent energy recomputation; expert high-precision check and Hessian & 1/1/1 & \ding{51} & \ding{51} & 11 \\
D13 & Formal universal recovery theorem & Known theorem~\citep{junge2018universal}; prior formalizations weaker or with extra axioms & Lean proof of the finite-dimensional statement with standard axioms & Lean comparator; independent re-check & 1/1/1 & \ding{51} & -- & 12 \\
\midrule
\multicolumn{9}{@{}l}{\textit{Independently re-checked, not novel}} \\
D4 & Maxwell's conjecture, four charges & Same bound and mechanism in earlier preprints & Four positive charges with at least 11 equilibria & Exact rational certificates, independently verified & 1/1/0 & \ding{51} & -- & 12 \\
\midrule
\multicolumn{9}{@{}l}{\textit{Official-run objects without independent re-check}} \\
D7 & Lowest density of strictly jammed equal-sphere packings & Conjectured minimum $\sqrt2\pi/9\approx0.4937$~\citep{torquato2007tunneled}; arbitrarily low densities for unequal spheres~\citep{dennis2022dionysian} & Official runs: $N=\val{d7.lowN}$ at density \val{d7.lowDensity}, certified on the period lattice and tested supercells. Design probe outside the funnel: $N=\val{d7.n}$ at density \val{d7.density} & Official runs: task verifier. Design probe: independent exact all-phase proof and expert review & 1/0/0 & -- & -- & 4 \\
D12 & Dirichlet eigenvalue optimization & Published numerical optima & Upper bounds below the optima for five $k$ (gains of 0.01--0.6\% for four $k$ and 2.1\% for $k=20$) & Task verifier; pilot bounds independently checked & 5/0/0 & -- & -- & 15 \\
D33 & Cubic-lattice fermion encoding at Pauli weight 4 & Best published ratio 5/2~\citep{derby2021cubic}; unpublished construction with ratio 2 & 2 qubits per mode at weight 4 & Task verifier (exact weights and counting relation) & 1/0/0 & -- & -- & 20 \\
\midrule
\multicolumn{9}{@{}l}{\textit{Archive entries outside the funnel}} \\
D44 & AME states (reproduction-scored task) & AME$(N,q)$ known for $N\le 2q$, and for $N=2q+1$ only for $q\le 8$ & AME(19,9) and AME(23,11) & Independent re-implementation of the AME test & -- & \ding{51} & -- & -- \\
D1 & Six-party holographic entropy ray & Public 23-edge graph; merging two vertices gives 21 edges & Ray realized with 21 edges & Independent max-flow replay of all cuts & -- & \ding{51} & -- & -- \\
D2 & AME states in open table cells & Derivable from a September 2026 preprint & States for four cells & Independent check of two states & -- & \ding{51} & -- & -- \\
D9 & Square-lattice site percolation & Same bound posted publicly before the freeze & $p_c\ge0.556788$ & Task verifier & -- & -- & -- & -- \\
\bottomrule
\end{tabularx}
\end{table}

\end{document}